\documentclass{article}
\usepackage{iclr2027_conference,times}
\usepackage{amsmath,amssymb,booktabs,graphicx}
\usepackage{colortbl}
\usepackage[normalem]{ulem}
\usepackage{float}
\newcommand{\prodel}[1]{}

\usepackage{algorithm,algpseudocode}
\makeatletter
\let\paper@float@makebox\float@makebox
\renewcommand{\float@makebox}[1]{\color@vbox\normalcolor\paper@float@makebox{#1}\color@endbox}
\makeatother
\usepackage{hyperref}
\usepackage{xurl}
\hypersetup{hidelinks}
\newtheorem{proposition}{Proposition}

\title{Learning Token-Population Geometry\\for Sparse Mixture-of-Experts}
\author{\normalfont\textbf{Yiyang Guo}\textsuperscript{1}, Rui-Jie Zhu\textsuperscript{1}, Jing Qiao\textsuperscript{1},\\
Zhongzhu Zhou\textsuperscript{2,\textdagger}, Hao Ye\textsuperscript{1,\textdagger,*}\\[0.5em]
\textsuperscript{1}University of California, Santa Cruz\\
\textsuperscript{2}FutureMLS}
\iclrfinalcopy
\begin{document}
\maketitle
\begingroup
\renewcommand{\thefootnote}{\fnsymbol{footnote}}
\footnotetext[1]{Correspondence: \href{mailto:yehao@ucsc.edu}{\texttt{yehao@ucsc.edu}}.}
\footnotetext[2]{Joint supervision.}
\endgroup
\lhead{}
\renewcommand{\headrulewidth}{0pt}

\begin{abstract}
Routing in sparse mixture-of-experts models governs both token-level computation and each expert's training population. Load balancing regulates expert traffic, not how assigned representations are organized in hidden space. Measurements of assigned inputs in DeepSeek-V4-Flash and MiniMax-M2.7 show separated mean directions and local groupings, motivating historical population geometry as a training reference. We introduce the Geometry-Guided Learnable Router (GGLR), which maintains exponential moving average (EMA) population means to center and scale the selector inputs in population-relative coordinates and uses target-direction changes to guide router updates, while selection-only biases separately regulate utilization. We analyze how these coordinates transform pairwise logits and show that under stationary zero-mean, temporally uncorrelated observation noise of constant variance, steady-state EMA reduces the mean-estimation error relative to a single nonempty interval while leaving within-population variation unchanged. In a single matched comparison of 1.79-billion-parameter models trained on Nemotron-CC-v2, GGLR achieves the lowest validation loss and global load imbalance across eight routing methods, cutting global maximal violation by 23.1\% relative to gain-normalized loss-free balancing while lowering perplexity. Across the five core methods evaluated for geometry, GGLR yields the largest mean-direction separation and, among the four with learned selectors, the lowest router-row overlap. A matched-scaling control that keeps task-displacement scaling fixed while removing the target-direction increment on executed steps supports the geometric update's contribution to lower loss and global imbalance.
\end{abstract}

\section{Introduction}

Sparse mixture-of-experts (MoE) models scale model capacity while activating only a small subset of experts for each token, allowing parameter capacity to grow without a proportional increase in per-token computation \citep{shazeer2017outrageouslylargeneuralnetworks,lepikhin2020gshardscalinggiantmodels,fedus2022switchtransformersscalingtrillion}. Repeated router assignments determine which experts process each token and define the input populations used to train each expert, motivating prior work on routing stability \citep{dai-etal-2022-stablemoe}, expert specialization \citep{dai2024deepseekmoeultimateexpertspecialization}, and representation geometry \citep{ICLR2025_854a9ab0}.

\begin{figure}[H]
\centering
\includegraphics[width=\linewidth]{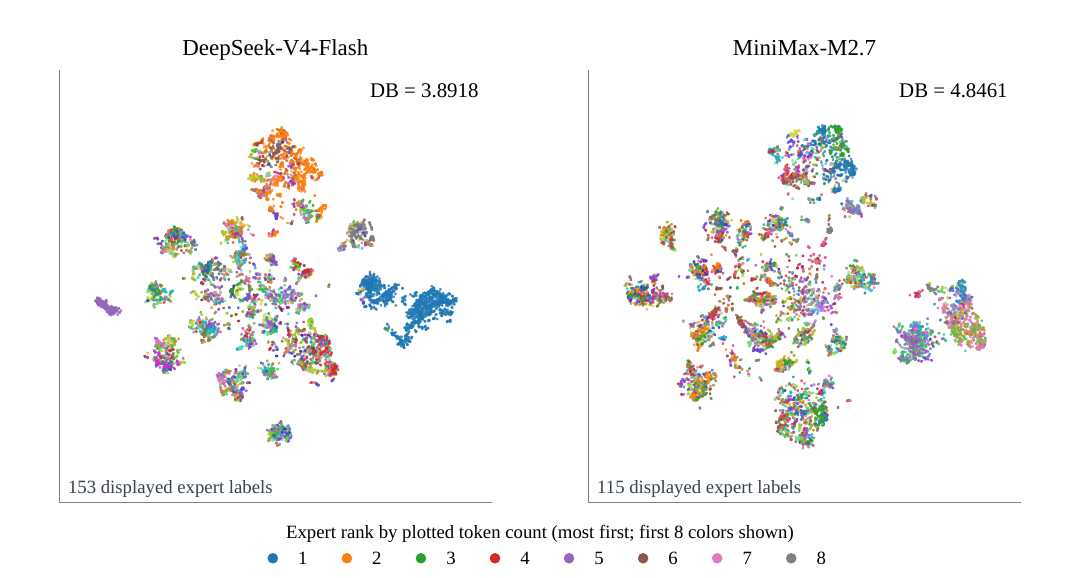}
\caption{\textbf{Final-layer expert-input geometry in DeepSeek-V4-Flash and MiniMax-M2.7.} Independently fitted t-distributed stochastic neighbor embedding (t-SNE) projections of 8,192 final-layer hidden-state inputs per model, obtained under each model's native tokenization and representation space. Each point represents a token and is colored by the within-panel frequency rank of one assigned expert; matching colors indicate the same rank rather than the same expert across models (see Appendix~\ref{app:clusterprotocol} for the single-label rule). Davies--Bouldin (DB) indices computed on the original vectors before projection are 3.8918 and 4.8461, where lower values indicate tighter within-group dispersion relative to separation between group means.}
\label{fig:publicclusters}
\end{figure}

Load balancing regulates how frequently experts are selected and limits persistent utilization skew \citep{fedus2022switchtransformersscalingtrillion,wang2024auxiliarylossfreeloadbalancingstrategy}, yet balanced assignment counts do not determine how an expert's assigned representations are organized in hidden space. In two trained public MoEs, DeepSeek-V4-Flash~\citep{deepseek2026v4} and MiniMax-M2.7~\citep{minimax2026m27}, respectively, expert-input population means yield mean pairwise cosine distances of 0.58 and 0.56 averaged over MoE layers, learned router weight rows yield mean pairwise cosines of 0.17 and 0.37 over learned-selector layers, and final-layer inputs form local groupings in each model's own representation space (Table~\ref{tab:publicmain}; Figure~\ref{fig:publicclusters}). Because expert-assigned inputs carry measurable geometric structure beyond traffic counts, we test whether historical population geometry can serve as an explicit reference for task-trained routing.

Standard learned routers train expert preferences through the language modeling (LM) objective, leaving past assignment structure implicit in their weights. Geometric routers make that structure explicit: Online K-means, for example, maintains running means of assigned inputs and routes directly by cosine similarity to those centroids plus load biases \citep{ahrac2026routerslearngeometryexperts}. Using centroid similarity as the routing rule ties selection directly to running means, whereas we seek to use historical population geometry while retaining task-trained expert preferences.

\begin{figure*}[t]
\centering
\includegraphics[width=\textwidth]{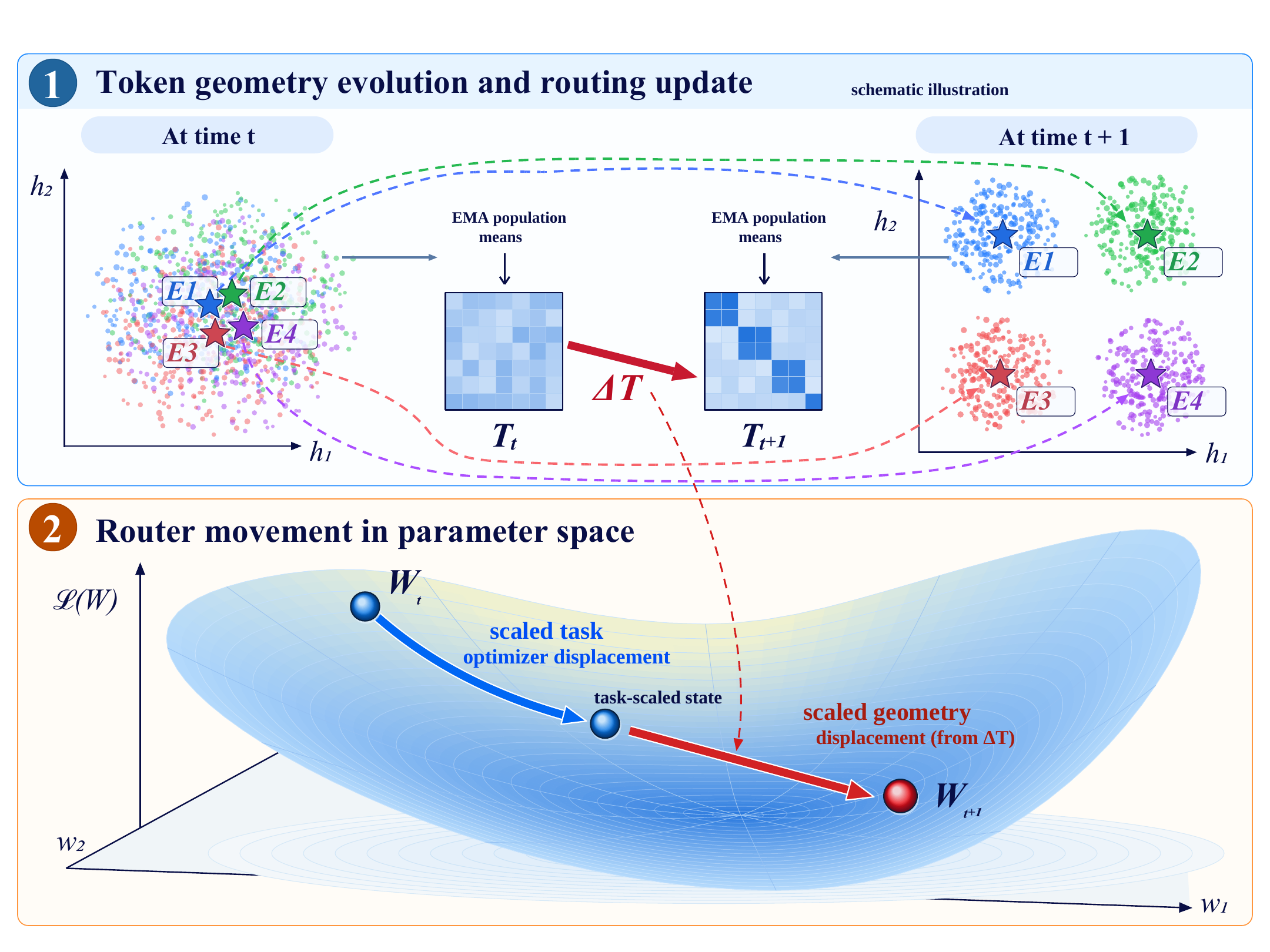}
\caption{\textbf{Schematic overview of GGLR.} The upper panel illustrates defining reference directions from historical expert-input means, and the lower panel illustrates combining scaled task and geometric displacements for one executed direct update (labeled $t$ and $t+1$ in the graphic, corresponding to the pre-update and post-update states in Section~\ref{sec:router-updates}).}
\label{fig:gglr_overview}
\end{figure*}

We introduce the \textbf{Geometry-Guided Learnable Router (GGLR)}, which maintains exponential moving average (EMA) population means as a reference for a learnable router. Rather than routing directly by centroid similarity, GGLR uses the collective geometry of these means to center and scale selection inputs. On each executed optimizer step, GGLR blends changes in the means' centered unit directions with down-weighted task-optimizer displacements to update the router. Language-modeling gradients optimize the router weights, and separate selection biases regulate utilization (Figure~\ref{fig:gglr_overview}).

In controlled 1.79-billion-parameter experiments on Nemotron-CC-v2 with one shared training seed, GGLR achieves lower validation loss and global load imbalance than all seven routing baselines rather than trading one against the other. Across three matched training seeds, GGLR also attains lower Nemotron-CC-v2 validation loss and WikiText-2 perplexity than both Original loss-free balancing (LFB) and LFB + gain normalization on every seed and in mean. Ablations with the original shared seed separately test the geometric target-direction update against matched task-step scaling and the population-relative coordinate transform against unit-normalized selection inputs.

\section{Related Work}
\paragraph{Sparse routing, load control, and representation content.}
Sparse routing activates a few experts per token; repeated assignments determine both expert traffic and the input populations from which experts learn. Frequency- and probability-based balancing constrain that traffic \citep{shazeer2017outrageouslylargeneuralnetworks,lepikhin2020gshardscalinggiantmodels,fedus2022switchtransformersscalingtrillion}. Stable and Transferable Mixture-of-Experts (ST-MoE) router z-loss stabilizes logits \citep{zoph2022stmoedesigningstabletransferable}, while BASE solves a balanced linear assignment problem during training to equalize expert token counts \citep{lewis2021baselayerssimplifyingtraining}. Hash Layers instead selects expert parameters using fixed token hashes, either random or constructed to balance training-token frequencies, without enforcing equal per-batch loads \citep{roller2021hashlayerslargesparse}. Recent load-control rules turn expert loads into selection-bias updates \citep{wang2024auxiliarylossfreeloadbalancingstrategy,deepseekai2025deepseekv3technicalreport} or averaged routing probabilities into auxiliary coefficients \citep{chen2026phibalancingmixtureofexpertstraining}; DeepSeek-V3 also pairs its biases with unbiased gains and a sequence loss. Load statistics describe traffic; GGLR additionally uses historical means of assigned inputs to define population-relative selection coordinates for its task-trained router, while separate biases regulate utilization.

\paragraph{Expert specialization and geometric references.}
GGLR's geometric reference differs from routes that stabilize assignments or partition capacity. StableMoE freezes distilled assignments, DeepSeekMoE separates fine-grained and shared capacity, and MoEfication partitions feed-forward functions \citep{dai-etal-2022-stablemoe,dai2024deepseekmoeultimateexpertspecialization,zhang2022moeficationtransformerfeedforwardlayers}. Geometric routers shape the selection space through feature rescaling in Adaptive Clustering (AC; \citealp{ICLR2025_854a9ab0}), row orthogonality in similarity-preserving routers for MoE load balancing (SimBal; \citealp{omi2025loadbalancingmixtureexperts}), or prototype alignment \citep{yang2025latentprototyperoutingachieving}; Online K-means chooses from running centroids plus load biases \citep{ahrac2026routerslearngeometryexperts}. GGLR instead uses EMA population means to center and scale the inputs to a task-trained router, so learned rows set preferences while biases regulate load.

Prior work compares neural representation geometry through contextual anisotropy, structural probes, low-dimensional maps, centered kernel alignment (CKA), alignment/uniformity, isotropy corrections, and fine-grained analyses \citep{ethayarajh-2019-contextual,hewitt-manning-2019-structural,hernandez-andreas-2021-low,pmlr-v97-kornblith19a,pmlr-v119-wang20k,rajaee-pilehvar-2021-fine-tuning,bihani-rayz-2021-low,pmlr-v130-liu21d,fuster-baggetto-fresno-2022-anisotropy,pmlr-v202-yang23m}. To examine how different routers organize hidden states in our controlled models, we recompute expert-input means from each model's actual assignments and compare both those means and the learned router rows.

\section{\texorpdfstring{Geometry-Guided Learnable Router}{Geometry-Guided Learnable Router}}
\label{sec:method}

Because each token is routed to multiple experts, router assignments induce overlapping per-expert input multisets that provide the historical reference for GGLR's coordinate transform and parameter updates.

\subsection{Expert Populations Induced by Routing}
\label{sec:populations}

Consider an MoE layer with $E$ experts $F_e:\mathbb R^d\rightarrow\mathbb R^d$ and input representations $\{\mathbf h_i\}_{i=1}^{N}$, where $d$ is the hidden width and $N$ is the number of input tokens. For each input, the router selects $K$ experts and combines their outputs as
\begin{equation}
\mathcal A_i
=
\operatorname{TopK}_{e}\{q_e(\mathbf h_i)+b_e\},
\qquad
\mathbf y_i
=
\sum_{e\in\mathcal A_i}
g_{i,e}F_e(\mathbf h_i),
\label{eq:routing}
\end{equation}
where $q_e(\mathbf h_i)$ is the selection affinity, $b_e$ is the
selection bias, and $g_{i,e}$ is the output gain.
Biased selection scores determine expert participation, whereas gains determine the contributions of the selected experts.

These assignments induce an input population for each expert,
\begin{equation}
\mathcal B_e
=
\{\!\{\,\mathbf h_i:e\in\mathcal A_i\,\}\!\},
\label{eq:population-set}
\end{equation}
where the multiset contains each representation once for every assignment to expert $e$. A token contributes to every selected expert, so the populations need not form a disjoint partition. Let $\ell_e=|\mathcal B_e|$ denote the assignment count and $f_e=\ell_e/N$ the selection frequency per token. Since $\sum_e f_e=K$, the uniform utilization target is $K/E$.

\subsection{\texorpdfstring{Population-Relative Selection}{Population-Relative Selection}}
\label{sec:relative-routing}

To incorporate population information without using running means directly as selector centroids, GGLR uses each expert's EMA population mean $\mathbf c_e\in\mathbb R^d$ to define a common coordinate system for learned routing. Specifically, the population center, population radius, and transformed selection input are
\begin{equation}
\mathbf a=\frac1E\sum_{e=1}^E\mathbf c_e,
\qquad
R=\sqrt{\frac1E\sum_{e=1}^E\|\mathbf c_e-\mathbf a\|_2^2},
\qquad
\mathbf x(\mathbf h)=\frac{\mathbf h-\mathbf a}{\max\{R,\epsilon_r\}},
\label{eq:coordinates}
\end{equation}
where $\epsilon_r=10^{-8}$. The population center $\mathbf a$ weights EMA population means equally rather than by assignment count, and the population radius $R$ measures their root mean square distance from that center. The transformation expresses an input relative to the historical populations and at the scale of their spread. Using a shared population radius preserves relative residual lengths, unlike normalizing each residual separately.

GGLR uses these coordinates for selection and the original input direction for output weighting. Both affinities share a learned matrix $\mathbf W\in\mathbb R^{E\times d}$, with row $\mathbf w_e^{\mathsf T}$ associated with expert $e$,
\begin{equation}
\widehat{\mathbf h}=\frac{\mathbf h}{\max\{\|\mathbf h\|_2,\epsilon_r\}},
\qquad
q_e(\mathbf h)
=
\sigma\!\left(
\mathbf w_e^{\mathsf T}\mathbf x(\mathbf h)
\right),
\qquad
\gamma_e(\mathbf h)
=
\sigma\!\left(
\mathbf w_e^{\mathsf T}\widehat{\mathbf h}
\right),
\label{eq:affinity}
\end{equation}
where $\sigma(u)=(1+\exp(-u))^{-1}$. The selection affinity $q_e$ evaluates learned preferences relative to the population reference, whereas the gain affinity $\gamma_e$ uses the uncentered unit input direction $\widehat{\mathbf h}$. With the hidden input $\mathbf h$, router matrix $\mathbf W$, and selected experts $\mathcal A(\mathbf h)$ held fixed, changes to the historical center $\mathbf a$ or radius $R$ leave the normalized output weights unchanged, although the historical reference can still change which experts are selected. Router rows are not normalized, leaving both their directions and norms learnable.

The biased selection scores $q_e(\mathbf h)+b_e$ determine the selected set through Equation~\ref{eq:routing}. Write $\mathcal A(\mathbf h_i)=\mathcal A_i$ and $g_e(\mathbf h_i)=g_{i,e}$. Within that set, we normalize the gain affinities,
\begin{equation}
g_e(\mathbf h)
=
\frac{\gamma_e(\mathbf h)}
{\sum_{j\in\mathcal A(\mathbf h)}\gamma_j(\mathbf h)},
\qquad e\in\mathcal A(\mathbf h),
\label{eq:combination}
\end{equation}
so the selected gains sum to one. Experts receive the original representation $\mathbf h$, not the transformed input $\mathbf x(\mathbf h)$. The population-relative coordinates and selection biases do not enter the gain affinities explicitly, although they affect the selected set and hence gain normalization. During backpropagation, gradients are computed through the selected gains and the shared router matrix, treating the discrete selected set as fixed.

Following \citet{wang2024auxiliarylossfreeloadbalancingstrategy}, we regulate utilization through a separate bias update applied when the optimizer step is executed on a processed interval,
\begin{equation}
b_e
\leftarrow
b_e+\alpha\,\operatorname{sign}
\left(\frac{K}{E}-\bar f_e\right),
\label{eq:bias-update}
\end{equation}
where $\bar f_e$ is the mean global selection frequency over that processed interval's microbatches and $\alpha=0.001$ in our experiments. When an optimizer step is skipped due to non-finite gradient norms, this bias update is skipped as well. When applied, it increases the bias of underutilized experts and decreases that of overutilized experts. Biases enter selection after the sigmoid and are excluded from the gain affinities.

\subsection{Estimating the Population Reference}
\label{sec:population-reference}

To track evolving expert input populations while retaining assignment history, GGLR maintains an EMA of the population mean observed for each expert. Raw input sums and assignment counts accumulate across all gradient-accumulation microbatches and are all-reduced once across processes after the final backward pass. Each processed training interval then performs one EMA update; per-forward selected-frequency aggregation remains a separate statistic for the bias update. For inputs assigned to expert $e$ in its $r$th nonempty processed interval, let $\mathcal B_{e,r}$ be the input multiset with $n_{e,r}=|\mathcal B_{e,r}|$. The corresponding observed population mean and EMA population mean are
\begin{equation}
\mathbf m_{e,r}=\frac1{n_{e,r}}\sum_{\mathbf h\in\mathcal B_{e,r}}\mathbf h,
\qquad
\mathbf c_{e,r}=\beta\mathbf c_{e,r-1}+(1-\beta)\mathbf m_{e,r},
\label{eq:ema}
\end{equation}
with $\beta=0.99$ in our experiments.

Before the first processed interval of a fresh run, the trainer saves the random-number-generator (RNG) states and runs a no-gradient forward pass on the first actual training microbatch. Each expert's initial reference $\mathbf c_{e,0}$ is set to its assigned-input mean on that microbatch if observed, or to its original router row otherwise. The trainer then subtracts the equally weighted mean of all resulting references, normalizes each centered row, and initializes all router weight rows from these target directions. Finally, it restores the RNG states and replays that same microbatch for training. Thereafter, each nonempty processed interval contributes one observed population mean to the EMA with coefficient $1-\beta$, regardless of the number of assigned tokens. This EMA update executes on processed intervals even when a subsequent optimizer step is skipped due to non-finite gradient norms. The EMA therefore weights observations by recency rather than weighting all historical tokens equally. An expert with zero assigned tokens in an interval retains its previous EMA mean without advancing its nonempty-interval index $r$. Let $\tau$ index processed training intervals after the initial bootstrap, and let $r_e(\tau)$ denote the number of nonempty intervals accumulated by expert $e$ through processed interval $\tau$. The EMA reference after processed interval $\tau$ used in Section~\ref{sec:router-updates} is $\mathbf c_e(\tau)=\mathbf c_{e,r_e(\tau)}$.

\subsection{\texorpdfstring{Geometry-Guided Router Learning}{Geometry-Guided Router Learning}}
\label{sec:router-updates}

GGLR also uses population evolution to guide parameter updates without requiring the learned router rows to match the target directions. Assuming the centered EMA population means $\mathbf c_e(\tau)-\mathbf a_\tau$ are nonzero after processed interval $\tau$, define the target-direction matrix by
\begin{equation}
\mathbf T_\tau[e,:]=\left(\frac{\mathbf c_e(\tau)-\mathbf a_\tau}{\|\mathbf c_e(\tau)-\mathbf a_\tau\|_2}\right)^{\!\mathsf T},
\qquad
\mathbf a_\tau=\frac1E\sum_{j=1}^E\mathbf c_j(\tau).
\label{eq:target}
\end{equation}
Each row of $\mathbf T_\tau$ is the centered unit direction of an EMA population mean, using the equally weighted population center from Equation~\ref{eq:coordinates}.

On a processed interval, let $\mathbf W_{\mathrm{pre}}$ and $\mathbf T^{\mathrm{pre}}$ denote the router state and target-direction matrix at the start of the interval. When the optimizer and direct router updates execute, let $\mathbf W^{\mathrm{opt}}$ denote the router state after the task optimizer step, and let $\mathbf T^{\mathrm{post}}$ denote the target-direction matrix formed from the interval's updated EMA means. GGLR then combines the optimizer displacement with the target-direction change,
\begin{equation}
\mathbf W_{\mathrm{post}}=\mathbf W_{\mathrm{pre}}+(1-\lambda)\bigl(\mathbf W^{\mathrm{opt}}-\mathbf W_{\mathrm{pre}}\bigr)+\lambda\bigl(\mathbf T^{\mathrm{post}}-\mathbf T^{\mathrm{pre}}\bigr),
\label{eq:direct}
\end{equation}
with $\lambda=0.5$ in our experiments. Because EMA means update on processed intervals even when the optimizer and direct router updates are skipped, the target state can advance across an interval on which Equation~\ref{eq:direct} does not execute.

The geometric contribution depends on changes in the target directions rather than their current mismatch with the learned router rows. When the target directions are unchanged, the geometric term vanishes and only the scaled task-optimizer displacement remains. Appendix~\ref{app:direct} gives a two-dimensional scoring example.

Within each processed interval, the EMA means and selection biases used for routing remain fixed during the forward and backward passes. The accumulated assignments then update the EMA population means before gradient checking. When the optimizer step is not skipped, the direct router writeback is applied after the task optimizer and selection-bias update, without gradients or modifications to optimizer moments.

Algorithm~\ref{alg:gglr} summarizes one processed interval after the initial bootstrap; Appendix~\ref{app:algorithm} records full initialization and implementation details.

\begin{algorithm}[t]
\caption{One GGLR processed training interval}
\label{alg:gglr}
\begin{algorithmic}[1]
\Require Pre-update router $\mathbf W_{\mathrm{pre}}$, EMA means $\{\mathbf c_e\}$, bias $\mathbf b$,
microbatches $\{\mathcal M_s\}_{s=1}^{M}$, and coefficients $\beta,\alpha,\lambda$
\State Save interval-start target $\mathbf T^{\mathrm{pre}}$ from current $\{\mathbf c_e\}$ using Equation~\ref{eq:target}
\For{$s=1,\ldots,M$, keeping $\mathbf W_{\mathrm{pre}},\{\mathbf c_e\},\mathbf b$ fixed}
    \State Route $\mathcal M_s$ and combine outputs using
    Equations~\ref{eq:routing}--\ref{eq:combination}
    \State Accumulate detached raw hidden sums $\mathbf S_e$ and assignment counts $n_e$
    \State Record globally aggregated per-token selection frequencies $f_e^{(s)}$
    \State Backpropagate the microbatch task loss divided by $M$
\EndFor
\State All-reduce $\mathbf S_e$ and $n_e$ across processes
\State Apply Equation~\ref{eq:ema} once for each $n_e>0$; leave empty experts unchanged
\State Clip gradients and collect the returned primary gradient norm, along with the returned auxiliary gradient norm when a separate decoupled auxiliary gradient stream is active
\If{non-finite step skipping is disabled or all checked returned norms are finite}
    \State Save $\mathbf W_{\mathrm{pre}}$; apply the task optimizer to obtain $\mathbf W^{\mathrm{opt}}$
    \State Compute $\bar f_e=M^{-1}\sum_{s=1}^{M}f_e^{(s)}$ and update $\mathbf b$
    for subsequent intervals using Equation~\ref{eq:bias-update}
    \State Form $\mathbf T^{\mathrm{post}}$ from the updated EMA means using Equation~\ref{eq:target} and apply Equation~\ref{eq:direct} to obtain post-update router $\mathbf W_{\mathrm{post}}$
\EndIf
\end{algorithmic}
\end{algorithm}

\section{\texorpdfstring{Analysis of Population-Relative Routing}{Analysis of Population-Relative Routing}}
\label{sec:theory}
\subsection{Exposing Population Differences}
We first compare pairwise pre-sigmoid routing logit differences for unit-normalized inputs $\widehat{\mathbf h}$ (evaluated in the No Centroid ablation in Section~5.3) and GGLR's population-relative inputs $\mathbf x(\mathbf h)$, holding router rows and EMA means fixed. By contrast, Original LFB and LFB + gain normalization score the MLP-normalized MoE input directly (Section~\ref{sec:exp-setup}).

\begin{proposition}[Common-component removal and logit differences]
\label{prop:relative}
Let $\mathbf d_{ej}=\mathbf w_e-\mathbf w_j$, with $R>\epsilon_r$ and $\|\mathbf h\|_2>\epsilon_r$. The unit-input and population-relative logit differences, $\Delta^{\mathrm{unit}}_{ej}=\mathbf d_{ej}^{\mathsf T}\mathbf h/\|\mathbf h\|_2$ and $\Delta^{\mathrm{rel}}_{ej}=\mathbf d_{ej}^{\mathsf T}(\mathbf h-\mathbf a)/R$, satisfy
\begin{equation}
\Delta^{\mathrm{rel}}_{ej}
=\frac{\|\mathbf h\|_2}{R}\Delta^{\mathrm{unit}}_{ej}
-\frac{\mathbf d_{ej}^{\mathsf T}\mathbf a}{R}.
\label{eq:relativegap}
\end{equation}
If $\mathbf d_{ej}^{\mathsf T}\mathbf a=0$, population-relative coordinates preserve the sign and scale the gap magnitude by $\|\mathbf h\|_2/R$.
\end{proposition}

 For general learned rows, subtracting the center can also change that ordering. These statements concern pre-sigmoid logits; expert selection additionally depends on sigmoid affinities and selection biases. Appendix~\ref{app:relative} gives the proof and a shared-component example.

\subsection{Stationary Estimation Error}
Both selection coordinates and router-update directions depend on EMA population means. With a layer's input distribution and routing rule fixed, we compare the steady-state EMA population mean with a single nonempty processed-interval population mean. Under the stationary-noise assumptions below, this analysis separates within-population variation from mean-estimation error.

For an evaluation token $\mathbf H$, the error analysis draws an expert index $J$ uniformly over its two selected experts, with assignment probability $p_e=\Pr(J=e)$ and conditional population mean $\boldsymbol\mu_e=\mathbb E[\mathbf H\mid J=e]$. By contrast, the MoE layer itself computes a weighted sum of the selected experts' outputs using normalized gain weights (Equation~\ref{eq:combination}). Let $\widetilde{\boldsymbol\mu}_e$ be an estimate from reference observations independent of $\mathbf H$, either a single processed-interval population mean or, for the EMA, $\mathbf c_e$. Define $\mathcal E_{\mathrm{pop}}=\mathbb E\|\mathbf H-\widetilde{\boldsymbol\mu}_J\|_2^2$, where expectation includes tokens, indices, and estimates. Assume finite second moments and restrict sums to $p_e>0$.

\begin{proposition}[Stationary EMA summary error]
\label{prop:ema}
For expert $e$, let its $r$th nonempty processed-interval population mean be $\mathbf m_{e,r}=\boldsymbol\mu_e+\boldsymbol\varepsilon_{e,r}$, where EMA updates occur on processed training intervals (and can still be followed by a skipped optimizer update). Assume zero-mean, temporally uncorrelated noise across nonempty processed intervals with constant total variance $S_e=\mathbb E\|\boldsymbol\varepsilon_{e,r}\|_2^2$. Assume further that observation counts and assigned-population means have zero covariance, which is sufficient for observation-weighted and token-weighted population means to agree (Appendix~\ref{app:ema}). For fixed initialization and $0\le\beta<1$, compare a single nonempty processed-interval population mean with the steady-state EMA. Their summary errors are
\begin{equation}
\mathcal E_{\mathrm{batch}}=V_{\mathrm{within}}+\sum_e p_eS_e,\qquad
\mathcal E_{\mathrm{EMA}}=V_{\mathrm{within}}+
\frac{1-\beta}{1+\beta}\sum_e p_eS_e,
\label{eq:emabenefit}
\end{equation}
where $V_{\mathrm{within}}=\mathbb E\|\mathbf H-\boldsymbol\mu_J\|_2^2$ is variation within the fixed assigned populations.
\end{proposition}

Under these assumptions, GGLR's $\beta=0.99$ scales only the mean-estimation term by $1/199$ after initialization effects vanish \citep{knoth2018steadystatebehaviormultivariateexponentially}. Within-population variation is unchanged. Appendix~\ref{app:geometry} separates grouping and estimation error; Appendix~\ref{app:ema} derives the proof and corrections for drift, correlation, and observation weighting.

EMA-mean estimation errors affect selection through the population center and radius and router updates through target directions. With router parameters and selection biases fixed, Appendix~\ref{app:ema} gives a sufficient score-gap condition for recovering the exact-reference Top-2 set. For Equation~\ref{eq:direct}, Appendix~\ref{app:direct} shows that under the local real-arithmetic recurrence with ideal unit target directions on an uninterrupted sequence of executed updates where adjacent target states match, consecutive target-direction differences telescope and bound each expert's net geometric displacement by $2\lambda$. Separate expressions in Appendix~\ref{app:direct} track executed updates with finite-precision rounding residuals and skipped intervals.

\section{Experiments}
\label{sec:experiments}

\subsection{Experimental Setup}
\label{sec:exp-setup}

\paragraph{Model and training.}
All methods use the same decoder-only Transformer with 1.79 billion parameters, 16 MoE layers, and 32 routed experts per layer, selecting two experts per token. Models train on Nemotron-CC-v2 for approximately 100 billion tokens across a schedule of 63,579 training steps (processed intervals), with matching data splits, document order, effective batch size, and optimizer configuration. The eight-method endpoint comparison uses a single shared training seed (Run~A); GGLR, Original LFB, and LFB + gain normalization are additionally evaluated across three matched training seeds (Runs~A, B, and~C). Optimizers are momentum orthogonalized by Newton--Schulz (Muon) and adaptive moment estimation with decoupled weight decay (AdamW). Table~\ref{tab:setup} and Appendix~\ref{app:repro} provide the full architecture and training details.

\paragraph{Baselines.}
We compare GGLR with seven alternatives covering learned routing and direct routing from historical population means.
\begin{itemize}
    \item \textbf{Auxiliary-loss balancing} uses a learned Top-2 router with the Switch balancing objective and ST-MoE router z-loss \citep{fedus2022switchtransformersscalingtrillion,zoph2022stmoedesigningstabletransferable}.

    \item \textbf{Original LFB} uses learned sigmoid affinities with selection-only load biases and weights expert outputs directly by the selected affinities \citep{wang2024auxiliarylossfreeloadbalancingstrategy}.

    \item \textbf{LFB + gain normalization} normalizes the selected affinities before combining expert outputs while retaining the LFB selection rule.

    \item \textbf{Online K-means} selects experts using cosine similarity to running expert-input centroids together with load-correcting biases, updating the centroids from assigned inputs rather than task gradients \citep{ahrac2026routerslearngeometryexperts}.

    \item \textbf{Global-batch load-balancing loss (Global-batch LBL)} computes the Switch load-balancing loss using globally aggregated assignment frequencies.

    \item \textbf{Original LFB + SimBal} pairs Original LFB with near-orthogonal initialization and a Gram-matrix orthogonality penalty \citep{omi2025loadbalancingmixtureexperts}.

    \item \textbf{Adaptive Clustering with previous-layer mean absolute deviation (AC, previous-layer MAD)} rescales inputs using feature-dispersion weights computed from previous-layer Top-1 expert groups with Switch balancing \citep{ICLR2025_854a9ab0}.
\end{itemize}
Original LFB and LFB + gain normalization both use the original MoE input without router-specific unit normalization. Implementation details for all baselines are specified in Appendix~\ref{app:repro}.

\paragraph{Evaluation.}
At step 63,579, we freeze parameters and routing state and evaluate all methods under shared scoring protocols. Language-modeling quality is measured by validation loss (mean next-token negative log-likelihood) and perplexity (PPL) on 100.6 million held-out Nemotron-CC-v2 next-token targets, and by test PPL on all 318,523 WikiText-2 test targets.

Expert utilization is measured by mean absolute relative deviation, $\mathrm{MARD}_\ell = E^{-1}\sum_{e=1}^E |Ep_{\ell e}-1|$, and maximal violation, $\mathrm{MaxVio}_\ell = \max_e (Ep_{\ell e}-1)$, where $p_{\ell e}$ is expert $e$'s share of Top-2 assignments in layer $\ell$ \citep{wang2024auxiliarylossfreeloadbalancingstrategy}; lower values indicate better balance. Global load metrics aggregate assignments over the evaluation sample within each layer and then average across layers.

Geometry is evaluated on five core methods: GGLR, Auxiliary-loss balancing, Original LFB, LFB + gain normalization, and Online K-means. We sample 8,192 fixed token positions per layer shared across methods, using each model's own representations and actual routing assignments, and recompute evaluation population means from those assignments rather than from GGLR's stored EMA state. Appendices~\ref{app:results} and~\ref{app:repro} provide the detailed metrics, sampling procedures, and evaluation protocols.

\subsection{Language Modeling and Load Balance}
\label{sec:quality-load}
\begin{figure}[htbp]
\centering
\includegraphics[width=\linewidth]{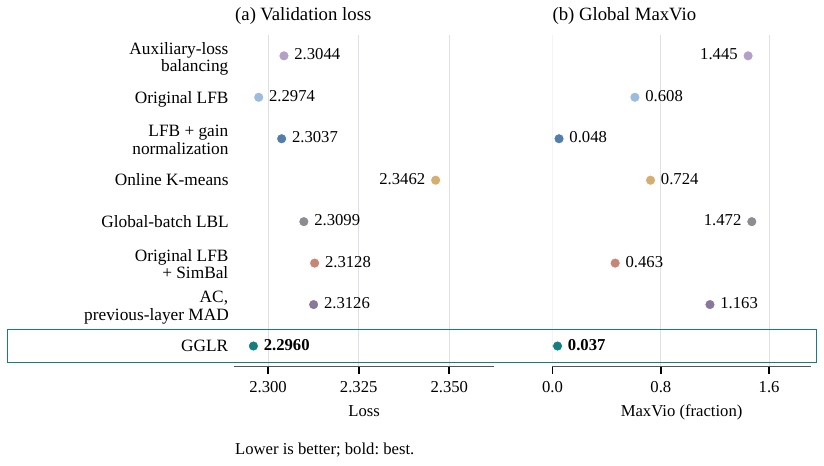}
\caption{\textbf{Validation loss and global MaxVio across eight routing methods.} Endpoints are measured at step 63,579 with one shared training seed on 100.6M held-out Nemotron-CC-v2 targets; lower is better. Global MaxVio is the maximum relative expert overload $(Ep_{\ell e}-1)$ expressed as a fraction of uniform load, averaged across 16 layers. The box marks GGLR and bold numbers mark the lowest values.}
\label{fig:rebuttal-quality}
\end{figure}

Prior work reports a quality--balance trade-off in MoE routing \citep{wang2024auxiliarylossfreeloadbalancingstrategy,ahrac2026routerslearngeometryexperts}; in our single-seed comparison, normalizing LFB's output gains cuts global MaxVio by 92.1\% at the cost of higher validation loss (Table~\ref{tab:main}). At step 63,579, GGLR achieves the lowest observed validation loss, global MARD, and global MaxVio across all eight routing methods (Figure~\ref{fig:rebuttal-quality}; Table~\ref{tab:rebuttal-endpoints}). Within the five-method core set, GGLR cuts global MaxVio by 23.1\% relative to LFB + gain normalization and by 94.0\% relative to Original LFB while lowering validation loss and attaining the lowest WikiText-2 test perplexity (Table~\ref{tab:main}).

In the five-method evaluation, the aggregate improvement extends to the most imbalanced layer. GGLR has the lowest worst-layer MARD and MaxVio, including a 74.4\% reduction in worst-layer MaxVio relative to LFB + gain normalization (Table~\ref{tab:layers}). Across complete, nonoverlapping 65,536-token evaluation windows, LFB + gain normalization achieves the lowest 95th-percentile (p95) MARD and MaxVio among all eight methods (p95 MaxVio 1.05 vs.\ 1.30 for GGLR; Tables~\ref{tab:rebuttal-endpoints} and~\ref{tab:complete}; Figure~\ref{fig:rebuttal-local}). GGLR improves both local metrics over Original LFB. GGLR's utilization advantage thus concerns global and worst-layer balance rather than uniformly lower local load variation. Appendix~\ref{app:results} reports the complete load profiles and entropy measurements.

Across three training seeds, GGLR achieves lower Nemotron-CC-v2 validation loss and WikiText-2 perplexity than both Original LFB and LFB + gain normalization on every matched seed and in three-seed mean (Figure~\ref{fig:rebuttal-seeds}; Table~\ref{tab:rebuttal-seeds}). Mean $\pm 1$ sample standard deviation (SD) validation loss is $2.301\pm 0.005$ for GGLR versus $2.306\pm 0.009$ for Original LFB and $2.308\pm 0.004$ for LFB + gain normalization, so the descriptive $\pm 1$ SD ranges overlap.

\subsection{Component Analysis}
In the single-seed ablation, \texttt{GGLR w/o Geometric Update} isolates the geometric update from task-step scaling by removing only the target-direction displacement while retaining input centering, shared-radius scaling, first-microbatch EMA population mean bootstrap, router initialization, and the $0.5$ task-update scaling. Full GGLR lowers validation loss (2.296 vs.\ 2.300), WikiText-2 perplexity, global MARD, and global MaxVio (0.0368 vs.\ 0.0605) relative to this control (Figure~\ref{fig:rebuttal-ablation}; Table~\ref{tab:rebuttal-ablation}). On 65K-token windows, full GGLR slightly lowers p95 MARD but increases p95 MaxVio. Separately, \texttt{No Centroid} retains the geometric update and unit-normalized selection inputs without population centering or radius scaling. Full GGLR and \texttt{No Centroid} reach nearly the same validation loss, yet full GGLR cuts global MaxVio from 0.1531 to 0.0368, whereas \texttt{No Centroid} attains lower WikiText-2 perplexity and 65K p95 MaxVio.

Across the single-seed sensitivity sweeps (Table~\ref{tab:rebuttal-ablation}; Figure~\ref{fig:rebuttal-sensitivity}), the default mixing coefficient $\lambda=0.5$ and EMA retention coefficient $\beta=0.99$ achieve the lowest validation loss, WikiText-2 perplexity, and global imbalance. By contrast, $\lambda=0.25$ (relative to $\lambda=0.5$) and $\beta=0$ (relative to $\beta=0.99$) yield lower 65K p95 MARD and MaxVio.

\subsection{Downstream Tasks}
We evaluate all eight routing methods zero-shot at the step-63,579 training endpoint on HellaSwag, PIQA, ARC-Easy, ARC-Challenge, and SST-2, averaging each checkpoint over three shared evaluation seeds (Table~\ref{tab:rebuttal-downstream}). On the shared training seed (Run~A) across all eight methods, GGLR attains the highest accuracy on ARC-Easy (56.19\%) and ARC-Challenge (25.94\%). Across three matched training seeds (Runs~A, B, and~C) for the three multi-seed methods, GGLR attains the highest equal-weight mean on four of the five tasks, while Original LFB leads on PIQA (69.66\%). As documented in Appendix~\ref{app:repro}, AC's previous-layer MAD rescaling is batch-dependent rather than strictly token-causal during evaluation.

\begin{table}[H]
\centering
\setlength{\tabcolsep}{3pt}
\caption{Zero-shot downstream accuracy (\%) at step 63,579. Each checkpoint's accuracy is averaged over three shared evaluation seeds. The top block compares all eight methods on the shared training seed (Run~A); the bottom block reports the equal-weight mean across three matched training seeds (Runs~A, B, and~C) for the three multi-seed methods (Appendix~\ref{app:repro}). Higher is better; bold values mark the highest accuracy in each column within each block.}
\label{tab:rebuttal-downstream}
\begin{tabular}{lrrrrr}
\toprule
Method & HellaSwag & PIQA & ARC-Easy & ARC-Challenge & SST-2 \\
\midrule
\multicolumn{6}{l}{\textit{Shared training seed (Run~A; all eight methods)}} \\
Auxiliary-loss balancing & 35.471 & 69.587 & 54.209 & 25.853 & 49.083 \\
Original LFB & 35.531 & \textbf{70.131} & 55.051 & 24.147 & 49.885 \\
LFB + gain normalization & \textbf{35.780} & 69.097 & 54.040 & 25.427 & 49.083 \\
Online K-means & 35.023 & 69.532 & 53.872 & 24.744 & \textbf{51.032} \\
Global-batch LBL & 35.332 & 69.206 & 53.030 & 24.659 & 49.083 \\
Original LFB + SimBal & 35.053 & 68.988 & 53.830 & 25.427 & 49.083 \\
AC, previous-layer MAD & 26.648 & 53.047 & 29.251 & 20.478 & 48.968 \\
GGLR & 35.720 & 69.967 & \textbf{56.187} & \textbf{25.939} & 50.459 \\
\midrule
\multicolumn{6}{l}{\textit{Three matched training seeds (Runs~A, B, and~C equal-weight mean)}} \\
Original LFB & 35.325 & \textbf{69.659} & 54.251 & 24.602 & 50.344 \\
LFB + gain normalization & 35.405 & 69.314 & 54.195 & 25.256 & 49.350 \\
GGLR & \textbf{35.640} & 69.097 & \textbf{54.924} & \textbf{26.451} & \textbf{51.147} \\
\bottomrule
\end{tabular}

\end{table}

\subsection{Runtime Efficiency}
GGLR fuses the pointwise selection and gain input transformations into one kernel followed by two separate router projections. Under the $2Ed$ convention, the extra projection adds 65.5k floating-point operations (FLOPs) per token per layer, or 0.52\% of the 12.58M-FLOP activated-expert linear forward compute. In two separate training runs using four B200 GPUs per run, observed mean throughput was 156.3k tokens/s/GPU for GGLR versus 162.0k tokens/s/GPU for Original LFB ($-3.53\%$; Figure~\ref{fig:rebuttal-efficiency} and Appendix~\ref{app:repro}).

\subsection{Population and Router Geometry}
\label{sec:geometry-results}
\begin{figure}[H]
\centering
\includegraphics[width=\linewidth]{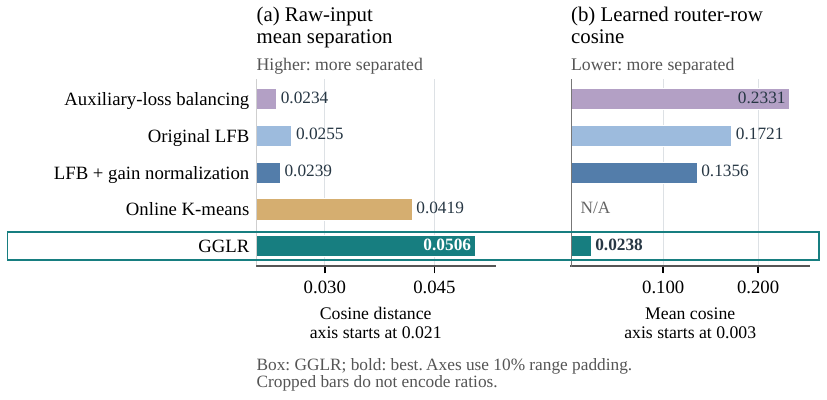}
\caption{Endpoint input-population and router-weight geometry. Left: mean cosine distance between evaluation population means at 8,192 shared token positions per layer, with larger values indicating more separated mean directions. Right: mean cosine between distinct learned router rows, with smaller values indicating less directional overlap. Both average per-layer statistics. Colors identify methods, the box marks GGLR, and bold numbers mark the largest mean separation and smallest directional overlap. The label not applicable (N/A) marks Online K-means, which has no learned router matrix.}
\label{fig:geometrymetrics}
\end{figure}

Across the five core methods, GGLR exhibits the largest separation between evaluation population means (cosine distance 0.051 vs.\ 0.042 for Online K-means) and the lowest directional overlap among the four learned selectors (mean router-row cosine 0.024; Figure~\ref{fig:geometrymetrics}).

We also measure explained variation---the layer-averaged ratio of between-expert to total squared variation, equivalently the fractional reduction in squared reconstruction error from using assigned-expert means instead of the layer mean under equally weighted evaluation Top-2 memberships (Appendix~\ref{app:geometrymetrics}; Table~\ref{tab:geometry}). GGLR explains 9.30\%, exceeding all learned-router baselines, whereas Online K-means explains 11.83\% while recording higher validation loss and WikiText-2 perplexity.

To relate routing to observable input content, we measure normalized mutual information (NMI) \citep{JMLR:v11:vinh10a} between Nemotron-CC-v2 source category and expert identity (Table~\ref{tab:nmi}). GGLR attains the highest NMI when every Top-2 assignment receives equal weight (0.0379 vs.\ 0.0374 for Online K-means), whereas when each document receives equal total weight, GGLR (0.0302) remains above the learned-router baselines but ranks below Online K-means (0.0318).

Figure~\ref{fig:populationclusters} shows independently fitted final-layer t-SNE projections \citep{JMLR:v9:vandermaaten08a}. On the original final-layer vectors grouped by a single recorded expert label, the DB index is lowest for GGLR (4.62 vs.\ 5.89--6.35 for the baselines), reflecting lower within-group dispersion relative to center separation. Appendix~\ref{app:clusterprotocol} details the visualization protocol, and Appendix~\ref{app:structural} summarizes the public-model measurements in Figure~\ref{fig:publicclusters}.

\section{\texorpdfstring{Discussion and Future Directions}{Discussion and Future Directions}}
The controlled experiments and ablations indicate that historical input geometry can guide a task-trained router alongside separate bias-based load control. Traffic counts and selection biases regulate how much load each expert receives, whereas population-relative coordinates and target-direction shifts incorporate historical representation structure into routing. In our 1.79-billion-parameter runs, GGLR lowered validation loss and global load imbalance relative to the compared baselines, and the matched-scaling control isolated the contribution of the geometric update. However, gain-normalized LFB achieved lower 65,536-token window load tails. In addition, Online K-means explained a larger share of assigned-input variation despite worse language-modeling quality. Together, these contrasting rankings show that global balance, local window balance, and input clustering measure distinct properties of routing. Whether these relationships hold at larger model scales and longer training horizons remains to be tested.

\section{Conclusion}
In 1.79-billion-parameter MoE training on Nemotron-CC-v2 over approximately 100 billion tokens, guiding a task-trained router with historical EMA population geometry alongside selection-only load biases improved language-modeling quality and global load balance together relative to the seven baselines under a shared training seed. The matched-scaling ablation showed that the geometric target-direction update contributed beyond reduced task-optimizer step scaling. Because gain-normalized LFB still led on 65,536-token window tails and Online K-means explained more assigned-input variation despite worse language modeling, improving global balance or input clustering does not by itself guarantee lower local load bursts or better next-token prediction.

\subsection*{\texorpdfstring{Reproducibility Statement}{Reproducibility Statement}}
The GGLR code repository is hosted at \href{https://github.com/FutureMLS-Lab/GGLR/commit/e1748b009af072d4fc55511a815f615acf03dae8}{GitHub}.
Appendix~\ref{app:repro} documents the training and evaluation procedures, including initialization, random-state handling, optimizer and numerical settings, data processing, shard construction, and evaluation protocols, while Appendix~B contains the assumptions and proofs for the theoretical results. Training from scratch requires the external Nemotron-CC-v2 dataset, DeepSeek-V3-0324 tokenizer files, and runtime environment specified in Appendix~\ref{app:repro}; loading an existing checkpoint for validation or perplexity evaluation additionally requires the saved model checkpoint and, for WikiText-2, the external WikiText-2 test split.

\subsection*{\texorpdfstring{Artificial intelligence (AI) use statement}{Artificial intelligence (AI) use statement}}
Large language model (LLM) assistants were used to organize, draft, and revise the manuscript and to help develop and check idealized mathematical analyses. LLM assistants also helped search for and identify relevant literature. The experimental measurements come from existing model evaluations, not generated data. Responsibility for the manuscript's claims, citations, analysis, and reported results rests with the authors.

\begingroup
\small
\setlength{\emergencystretch}{2em}
\bibliography{references-display}
\bibliographystyle{iclr2027_conference}
\endgroup

\clearpage
\appendix
\raggedbottom
\section{Supplementary Results}
\label{app:results}
\begin{figure}[tbp]
\centering
\includegraphics[width=\linewidth]{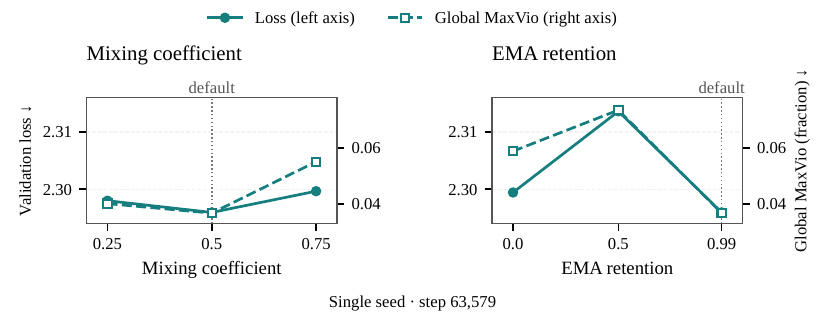}
\caption{\textbf{Sensitivity to mixing and EMA retention coefficients.} For Run~A at step 63,579, the left panel sweeps the mixing coefficient $\lambda\in\{0.25,0.5,0.75\}$ and the right panel sweeps the EMA retention coefficient $\beta\in\{0.0,0.5,0.99\}$. Solid lines with filled circles show Nemotron-CC-v2 validation loss (left axis), and dashed lines with open squares show global MaxVio as a fraction of uniform load (right axis). Lower is better; vertical dotted lines mark the default settings ($\lambda=0.5, \beta=0.99$), which achieve the lowest validation loss and global MaxVio in both sweeps.}
\label{fig:rebuttal-sensitivity}
\end{figure}

All controlled Nemotron-CC-v2 results follow the protocol in Appendix~\ref{app:repro}: five-method core comparisons (Table~\ref{tab:main}), eight-method endpoint comparisons (Table~\ref{tab:rebuttal-endpoints}), and component/coefficient ablations (Table~\ref{tab:rebuttal-ablation}; Figure~\ref{fig:rebuttal-sensitivity}) use the shared training seed of Run~A, while Original LFB, LFB + gain normalization, and GGLR are also evaluated across three matched training seeds (Runs~A, B, and~C; Table~\ref{tab:rebuttal-seeds}). Public-model measurements use their separate native samples. For the same GGLR Run-A checkpoint, two separate WikiText-2 evaluation passes are reported: Table~\ref{tab:main} reports 11.0892 with \texttt{add\_special\_tokens=true}, whereas Tables~\ref{tab:rebuttal-seeds} and~\ref{tab:rebuttal-ablation} report 11.088702 with \texttt{add\_special\_tokens=false}; both passes score 155 windows and 318,523 targets.

\begin{table}[H]
\centering
\caption{Matched endpoint results for a 1.79-billion-parameter MoE at step 63,579 (shared training seed, Run~A). Nemotron-CC-v2 uses 100.6 million held-out next-token targets; WikiText-2 uses all 318,523 test targets (Appendix~\ref{app:wikitext}). Global load measures aggregate assignments within each layer and average the 16 layer values. Lower is better in every metric column; bold values mark the lowest value in each column.}
\label{tab:main}
\setlength{\tabcolsep}{3.5pt}
\begin{tabular}{lrrrrr}
\toprule
& \multicolumn{4}{c}{Nemotron-CC-v2} & WikiText-2 \\
\cmidrule(lr){2-5}\cmidrule(lr){6-6}
Method & Loss & PPL & Global MARD & Global MaxVio & PPL \\
\midrule
Auxiliary-loss balancing & 2.304385 & 10.0180 & 0.277463 & 1.444699 & 11.1226 \\
Original LFB & 2.297426 & 9.9485 & 0.095787 & 0.608418 & 11.1513 \\
LFB + gain normalization & 2.303748 & 10.0116 & 0.016772 & 0.047822 & 11.1786 \\
Online K-means & 2.346233 & 10.4461 & 0.176536 & 0.723812 & 11.6657 \\
GGLR & \textbf{2.295957} & \textbf{9.9339} & \textbf{0.015173} & \textbf{0.036756} & \textbf{11.0892} \\
\end{tabular}
\end{table}

\begin{table}[htbp]
\centering
\setlength{\tabcolsep}{3pt}
\caption{Matched endpoint results for a 1.79-billion-parameter MoE at step 63,579 (shared training seed, Run~A) across eight routing methods. Nemotron-CC-v2 validation uses 100.6 million held-out next-token targets. Global load measures aggregate assignments within each layer and average across the 16 layers. Local 65K p95 metrics take the 95th percentile over nonoverlapping 65,536-token windows within each layer, then average across layers. Lower is better in every metric column; bold values mark the lowest value in each column.}
\label{tab:rebuttal-endpoints}
\begin{tabular*}{\linewidth}{@{\extracolsep{\fill}}lrrrrr@{}}
\toprule
Method & \shortstack{Validation\\loss} & \shortstack{Global\\MARD} & \shortstack{Global\\MaxVio} & \shortstack{65K p95\\MARD} & \shortstack{65K p95\\MaxVio} \\
\midrule
Auxiliary-loss balancing & 2.304385 & 0.277463 & 1.444699 & 0.343330 & 1.711739 \\
Original LFB & 2.297426 & 0.095787 & 0.608418 & 0.262151 & 1.766937 \\
LFB + gain normalization & 2.303748 & 0.016772 & 0.047822 & \textbf{0.175599} & \textbf{1.050526} \\
Online K-means & 2.346233 & 0.176536 & 0.723812 & 0.320822 & 1.543625 \\
Global-batch LBL & 2.309870 & 0.289528 & 1.472027 & 0.357483 & 1.771427 \\
Original LFB + SimBal & 2.312845 & 0.106091 & 0.462513 & 0.267887 & 1.608994 \\
AC, previous-layer MAD & 2.312568 & 0.232771 & 1.162820 & 0.302747 & 1.493195 \\
GGLR & \textbf{2.295957} & \textbf{0.015173} & \textbf{0.036756} & 0.211381 & 1.296055 \\
\bottomrule
\end{tabular*}

\end{table}

\begin{table}[htbp]
\centering
\setlength{\tabcolsep}{3pt}
\caption{Validation loss and WikiText-2 perplexity for GGLR, Original LFB, and LFB + gain normalization across three independent training seeds. The mean and sample standard deviation (SD) are computed across the three training seeds. Lower validation loss and perplexity are better; bold values indicate the lowest loss or perplexity within each matched training seed and the lowest three-seed mean.}
\label{tab:rebuttal-seeds}
\begin{tabular*}{\linewidth}{@{\extracolsep{\fill}}lrrr@{}}
\toprule
Method & \shortstack{Matched\\run} & \shortstack{Nemotron-CC-v2\\validation loss} & \shortstack{WikiText-2\\PPL} \\
\midrule
Original LFB & Run~A & 2.297426 & 11.151285 \\
Original LFB & Run~B & 2.315463 & 11.430313 \\
Original LFB & Run~C & 2.305621 & 11.234010 \\
\addlinespace[2pt]
LFB + gain normalization & Run~A & 2.303748 & 11.178577 \\
LFB + gain normalization & Run~B & 2.310209 & 11.302780 \\
LFB + gain normalization & Run~C & 2.309996 & 11.298857 \\
\addlinespace[2pt]
GGLR & Run~A & \textbf{2.295957} & \textbf{11.088702} \\
GGLR & Run~B & \textbf{2.305610} & \textbf{11.233590} \\
GGLR & Run~C & \textbf{2.300542} & \textbf{11.160323} \\
\midrule
Original LFB & Mean / Sample SD & 2.306170 $\pm$ 0.009031 & 11.271869 $\pm$ 0.143315 \\
LFB + gain normalization & Mean / Sample SD & 2.307984 $\pm$ 0.003670 & 11.260071 $\pm$ 0.070603 \\
GGLR & Mean / Sample SD & \textbf{2.300703} $\pm$ 0.004828 & \textbf{11.160872} $\pm$ 0.072445 \\
\bottomrule
\end{tabular*}

\end{table}

\begin{figure}[htbp]
\centering
\includegraphics[width=\linewidth]{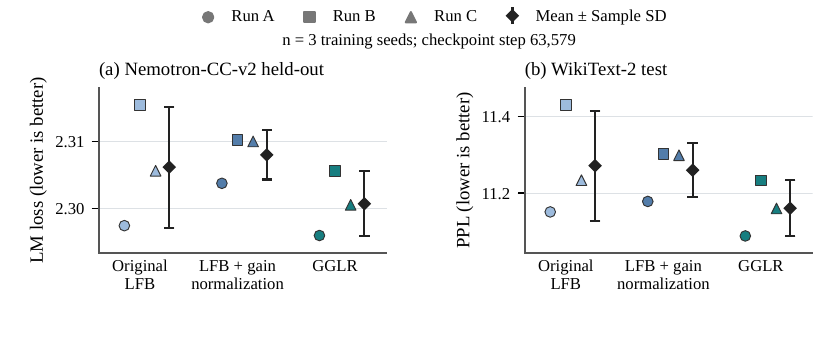}
\caption{\textbf{Validation loss and WikiText-2 perplexity across three training seeds.} Circles, squares, and triangles denote three matched training seeds (Runs~A, B, and~C) at step 63,579 ($n=3$); black diamonds and error bars denote the across-seed mean $\pm$ sample standard deviation (SD). Lower is better. GGLR achieves the lowest loss and perplexity on every matched seed, with overlapping $\pm 1$ SD ranges.}
\label{fig:rebuttal-seeds}
\end{figure}

\begin{table}[htbp]
\centering
\setlength{\tabcolsep}{3pt}
\caption{Component and coefficient ablation results for Run~A at step 63,579. GGLR w/o Geometric Update removes the geometric displacement while retaining input centering, radius scaling, first-microbatch bootstrap, and 0.5 task-update scaling. No Centroid uses unit-normalized selection inputs without population centering or radius scaling while retaining the geometric update. Lower is better in every metric column; bold values mark the lowest value in each column.}
\label{tab:rebuttal-ablation}
\begin{tabular*}{\linewidth}{@{\extracolsep{\fill}}lrrrrrr@{}}
\toprule
Setting & \shortstack{Validation\\loss} & \shortstack{WikiText-2\\PPL} & \shortstack{Global\\MARD} & \shortstack{Global\\MaxVio} & \shortstack{65K p95\\MARD} & \shortstack{65K p95\\MaxVio} \\
\midrule
GGLR & \textbf{2.295957} & 11.088702 & \textbf{0.015173} & \textbf{0.036756} & 0.211381 & 1.296055 \\
GGLR w/o Geometric Update & 2.299674 & 11.118872 & 0.023153 & 0.060546 & 0.212827 & 1.250683 \\
No Centroid & 2.295992 & \textbf{11.081410} & 0.058147 & 0.153094 & 0.218734 & 1.219704 \\
\addlinespace[2pt]
mixing coefficient 0.25 & 2.298002 & 11.136212 & 0.015393 & 0.040149 & 0.209044 & 1.286163 \\
mixing coefficient 0.75 & 2.299666 & 11.142013 & 0.021105 & 0.055121 & 0.249006 & 1.596512 \\
\addlinespace[2pt]
EMA retention coefficient 0 & 2.299441 & 11.158971 & 0.021227 & 0.058875 & \textbf{0.206414} & \textbf{1.203037} \\
EMA retention coefficient 0.5 & 2.313612 & 11.306886 & 0.027950 & 0.073561 & 0.248516 & 1.368877 \\
\bottomrule
\end{tabular*}

\end{table}

\begin{figure}[htbp]
\centering
\includegraphics[width=\linewidth]{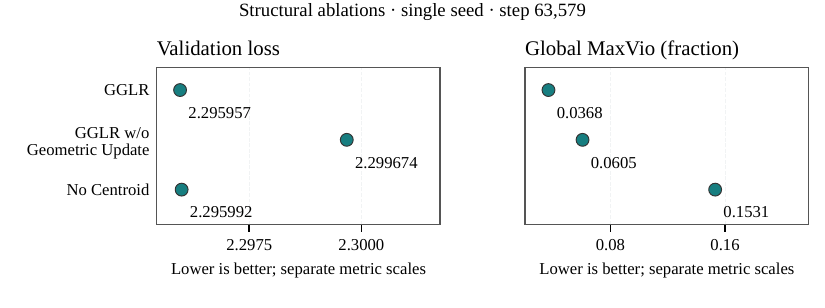}
\caption{\textbf{Structural component ablations for Run~A at step 63,579.} Panels show Nemotron-CC-v2 validation loss (left) and global MaxVio as a fraction of uniform load (right) on separate scales; lower is better. GGLR w/o Geometric Update retains input centering, shared-radius scaling, first-microbatch bootstrap, and 0.5 task-update scaling while removing the geometric displacement, yielding higher validation loss and global MaxVio than full GGLR. No Centroid retains the geometric update and unit-normalized selection inputs without population centering or radius scaling, matching validation loss closely while increasing global MaxVio.}
\label{fig:rebuttal-ablation}
\end{figure}

\clearpage
\subsection{Load and Source Association}
For layer $\ell$ in the evaluation sample, let $p_{\ell e}$ be expert $e$'s share of all actual Top-2 assignments, with $\sum_{e=1}^{E}p_{\ell e}=1$. We define
\begin{equation}
\mathrm{MARD}_{\ell}=\frac{1}{E}\sum_{e=1}^{E}|Ep_{\ell e}-1|,\qquad
\mathrm{MaxVio}_{\ell}=\max_{e=1,\ldots,E}(Ep_{\ell e}-1).
\label{eq:loadmetrics}
\end{equation}
Here, $E$ is the number of experts per layer. MARD averages absolute relative deviations from uniform assignment, whereas MaxVio measures the largest overload \citep{wang2024auxiliarylossfreeloadbalancingstrategy}; lower values indicate better balance. Global values aggregate all evaluation assignments within each layer and then average across layers. By contrast, training selection frequencies divide per-microbatch assignment counts by the number of tokens and sum to $K$ across experts.
For local load tails, we compute MARD and MaxVio in every complete, nonoverlapping 65,536-token window, take each measure's linearly interpolated p95 within each layer, and average the 16 percentiles. Lower values indicate smaller local imbalance. Normalized load entropy is $-\sum_e p_{\ell e}\log p_{\ell e}/\log E$, using aggregate assignment shares and setting zero-mass terms to zero. Its 16-layer mean reaches one under uniform utilization.

\begin{figure}[tbp]
\centering
\includegraphics[width=\linewidth]{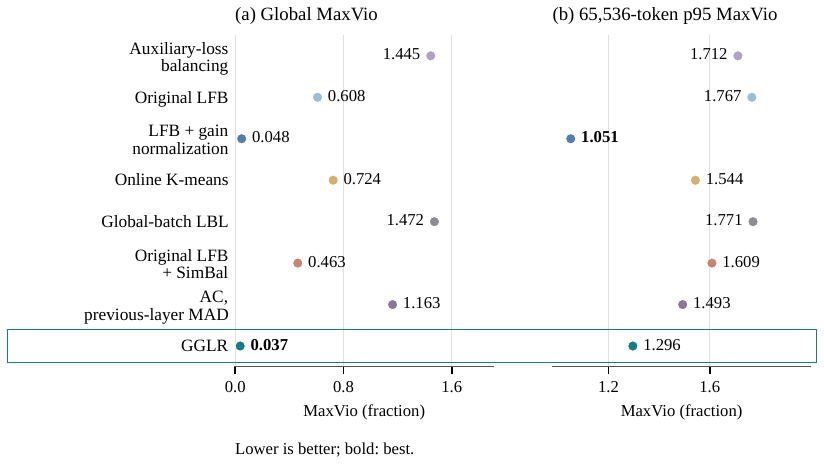}
\caption{\textbf{Global and local 65K-window MaxVio across eight routing methods.} Evaluated at step 63,579 (shared training seed, Run~A). Panel (a) shows global MaxVio and panel (b) shows 65K p95 MaxVio, both as fractions of uniform load; lower is better. The 65K p95 metric takes the 95th percentile over complete, nonoverlapping 65,536-token windows within each layer and averages across 16 layers. GGLR achieves the lowest global MaxVio, whereas LFB + gain normalization achieves the lowest local 65K p95 MaxVio.}
\label{fig:rebuttal-local}
\end{figure}

Table~\ref{tab:complete} reports the 65K-window p95 tails and normalized load entropy for the five core methods.
\begin{table}[H]
\centering
\caption{Supplementary load results on the shared evaluation sample. Tail measures are per-layer window p95 values averaged across layers; lower is better. Normalized entropy measures aggregate uniformity; higher is better. Bold values mark the lowest tail load and highest entropy in each column.}
\label{tab:complete}
\begin{tabular}{lrrr}
\toprule
Method & 65K p95 MARD & 65K p95 MaxVio & Entropy\\
\midrule
Auxiliary-loss balancing & 0.343330 & 1.711739 & 0.980388\\
Original LFB & 0.262151 & 1.766937 & 0.984779\\
LFB + gain normalization & \textbf{0.175599} & \textbf{1.050526} & 0.999895\\
Online K-means & 0.320822 & 1.543625 & 0.980506\\
GGLR & 0.211381 & 1.296055 & \textbf{0.999938} \\
\end{tabular}
\end{table}

Table~\ref{tab:layers} reports the maximum of each global-load measure across the 16 layers, together with its zero-indexed layer. These maxima expose concentrated imbalance that layer averages can dilute.
\begin{table}[H]
\centering
\caption{Worst-layer global load on the shared evaluation sample. Each maximum is taken after aggregating all evaluation assignments within each layer. Lower is better in both Value columns; bold values mark the lowest value in each Value column.}
\label{tab:layers}
\begin{tabular}{lrrrr}
\toprule
& \multicolumn{2}{c}{Largest MARD} & \multicolumn{2}{c}{Largest MaxVio}\\
Method & Value & Layer & Value & Layer\\
\midrule
Auxiliary-loss balancing & 0.469462 & 15 & 2.521183 & 15\\
Original LFB & 0.616244 & 1 & 4.989818 & 1\\
LFB + gain normalization & 0.072329 & 0 & 0.182296 & 0\\
Online K-means & 0.862501 & 0 & 5.891560 & 0\\
GGLR & \textbf{0.018927} & 13 & \textbf{0.046696} & 3 \\
\end{tabular}
\end{table}

\begin{figure}[H]
\centering
\includegraphics[width=\linewidth]{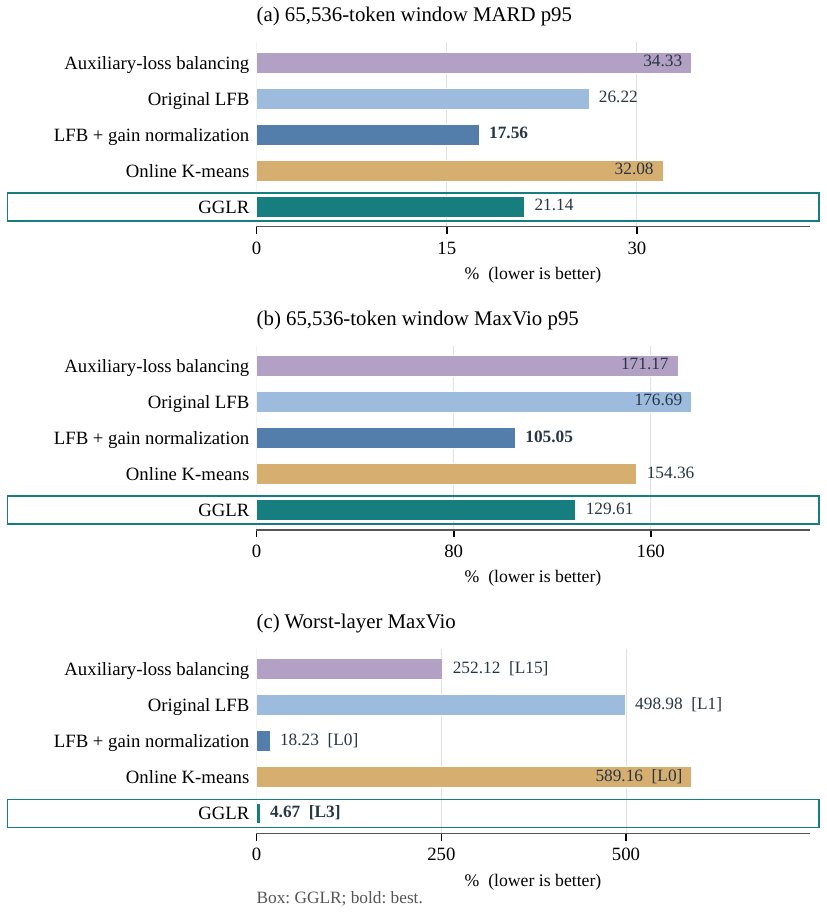}
\caption{\textbf{Local-window and worst-layer load comparisons; lower is better.} Mean absolute relative deviation (MARD) is the mean absolute percentage deviation from uniform expert load; maximal violation (MaxVio) is the maximum percentage overload ($100\times$ the corresponding fractional values reported in Tables~\ref{tab:rebuttal-endpoints}, \ref{tab:complete}, and~\ref{tab:layers}). In panel (c), L denotes the zero-based layer index (0--15 across the 16 MoE layers). Window tails take the 95th percentile over complete 65,536-token windows within each layer and then average across the 16 layers; worst-layer MaxVio takes the maximum after global aggregation within each layer. Colors identify methods, the box marks GGLR, and bold numbers mark the lowest values. GGLR has the lowest worst-layer overload; LFB + gain normalization has the lower local tails.}
\label{fig:loadprofiles}
\end{figure}

Source association uses NMI between Nemotron-CC-v2 source category and expert. Assignment weighting gives every actual Top-2 assignment equal mass; document weighting gives each document unit total mass. Results are averaged over 16 layers, where higher values indicate a stronger statistical association between source category and assigned expert identity. The document weighting removes direct document-length weighting. The shuffle reference permutes source-category labels across documents once using a fixed random seed, leaves expert assignments unchanged, and uses the same permutation for both weighting schemes.
NMI divides mutual information by the geometric mean of category and expert entropies. For all five methods, NMI exceeds the corresponding shuffled-label value under both weighting schemes (Table~\ref{tab:nmi}).
\begin{table}[H]
\centering
\caption{Source-category/expert NMI, averaged across 16 layers; higher NMI indicates stronger source association. Bold values mark the highest NMI under each weighting scheme. Each shuffle column uses the same fixed document-label permutation as a reference and is not ranked.}
\label{tab:nmi}
\begin{tabular}{lrrrr}
\toprule
& \multicolumn{2}{c}{Assignment weighting} & \multicolumn{2}{c}{Document weighting}\\
Method & NMI & Shuffle & NMI & Shuffle\\
\midrule
Auxiliary-loss balancing & 0.028399 & 0.000023 & 0.021265 & 0.000006\\
Original LFB & 0.033878 & 0.000035 & 0.025945 & 0.000008\\
LFB + gain normalization & 0.029069 & 0.000026 & 0.022351 & 0.000006\\
Online K-means & 0.037418 & 0.000031 & \textbf{0.031820} & 0.000007\\
GGLR & \textbf{0.037944} & 0.000037 & 0.030188 & 0.000008 \\
\end{tabular}
\end{table}

\subsection{Input and Router Geometry}
\label{app:geometrymetrics}
At each of 16 MoE layers, actual Top-2 memberships group raw pre-router hidden states at 8,192 fixed positions. Each token contributes equally to both selected experts. We compute an evaluation population mean $\overline{\mathbf h}_e$, the arithmetic mean of the assigned sample, for each active expert, independently of any stored EMA population mean. Input separation averages cosine distance over distinct expert-mean pairs and then over layers. The explained fraction averages the 16 ratios $V_{\mathrm{between}}/V_{\mathrm{total}}$, computed using the same-sample assignment shares and means. It measures the fractional reduction in squared summary error from conditioning on expert identity. Both measures apply to all five routers through their actual assignments.

Each router-weight row supplies an expert-specific direction and scale for selection. To measure directional overlap, we normalize the rows, exclude self-pairs, average pairwise cosines within each layer, and then average layers. This statistic covers the four learned selectors; Online K-means has no learned router matrix.

Because each checkpoint supplies its own representation, the explained fraction in Table~\ref{tab:geometry} provides a within-model, scale-normalized measure of squared-error reduction.
\begin{table}[H]
\centering
\caption{Assigned-input geometry. Input separation is the mean pairwise cosine distance between evaluation population means. Explained averages the same-sample squared-error reduction fraction across layers. Larger values indicate greater separation or explained variation, respectively; bold values mark the largest observed value in each column.}
\label{tab:geometry}
\begin{tabular}{lrr}
\toprule
Method & Input separation & Explained\\
\midrule
Auxiliary-loss balancing & 0.02339 & 6.72\% \\
Original LFB & 0.02548 & 6.17\% \\
LFB + gain normalization & 0.02391 & 6.36\% \\
Online K-means & 0.04195 & \textbf{11.83\%} \\
GGLR & \textbf{0.05057} & 9.30\% \\
\end{tabular}
\end{table}

\subsection{\texorpdfstring{Public-Model Structural References}{Public-Model Structural References}}
\label{app:structural}

DeepSeek-V4-Flash and MiniMax-M2.7 are measured on their respective 8,192-row native-tokenizer samples and model-local representation spaces (Figure~\ref{fig:publicclusters} and Table~\ref{tab:publicmain}). For the cross-layer input separation in Table~\ref{tab:publicmain}, evaluation population means retain the first two recorded expert indices per token from native Top-6 routing in DeepSeek-V4-Flash and native Top-8 routing in MiniMax-M2.7, while router-row cosines average over learned-selector layers. By contrast, for the final-layer projections and original-vector DB indices in Figure~\ref{fig:publicclusters}, each token takes a single label from the first recorded selected expert, giving DB values of 3.8918 across 153 displayed labels for DeepSeek-V4-Flash and 4.8461 across 115 displayed labels for MiniMax-M2.7. Figure~\ref{fig:populationclusters} reports final-layer projections and DB for the five controlled models on shared held-out positions; Appendix~\ref{app:repro} specifies layer sets and sampling.

\begin{table}[H]
\centering
\caption{Input and router geometry in two public MoE models, each measured on its own 8,192-row native-tokenizer sample and model-local representation space. Evaluation population means use the first two recorded expert indices per token from native Top-6 routing in DeepSeek-V4-Flash and Top-8 routing in MiniMax-M2.7. Input separation is the layer-mean cosine distance between these means; router cosine is the layer-mean cosine between learned rows.}
\label{tab:publicmain}
\begin{tabular}{lrr}
\toprule
Model & Input separation & Router-row cosine \\
\midrule
DeepSeek-V4-Flash & 0.57539 & 0.16722 \\
MiniMax-M2.7 & 0.55623 & 0.37073 \\
\bottomrule
\end{tabular}
\end{table}

\section{Population Geometry and Historical Estimation}
\subsection{\texorpdfstring{Population-Relative Coordinates and Common Components}{Population-Relative Coordinates and Common Components}}
\label{app:relative}
For a shared-component example, write $\mathbf h=\mathbf a+\mathbf u$ and $\mathbf c_e=\mathbf a+\mathbf v_e$, where $\sum_e\mathbf v_e=0$ and the nonzero residuals $\mathbf u,\mathbf v_e$ are orthogonal to $\mathbf a$. At the target direction $\mathbf w_e=\mathbf v_e/\|\mathbf v_e\|_2$, the orthogonality condition in Proposition~\ref{prop:relative} holds for every pair.

For Proposition~\ref{prop:relative}, expand the centered pairwise logit difference:
\begin{equation}
\frac{\mathbf d_{ej}^{\mathsf T}(\mathbf h-\mathbf a)}{R}
=\frac{\|\mathbf h\|_2}{R}\frac{\mathbf d_{ej}^{\mathsf T}\mathbf h}{\|\mathbf h\|_2}
-\frac{\mathbf d_{ej}^{\mathsf T}\mathbf a}{R}.
\end{equation}
When the two rows respond equally to the population center, the last term vanishes. In the shared-component model, each target direction is orthogonal to that center, which supplies this condition without constraining residual directions to be mutually orthogonal. The amplification concerns nonzero pairwise logit differences; a zero difference remains zero.

As a constructed two-dimensional illustration, take two EMA population means $(10,1)$ and $(10,-1)$, their center $(10,0)$ and radius $1$, target directions $(0,1)$ and $(0,-1)$, and token $(10,0.2)$. Unit-input logits have difference $0.4/\sqrt{100.04}$; relative-input logits have difference $0.4$. The factor $\sqrt{100.04}$ comes from the shared component dominating the raw norm. For arbitrary learned rows the removed center can change the ordering, and larger logit differences do not universally imply larger sigmoid differences. Actual selection uses both transformed affinities and expert-dependent biases.

Shared radius scaling preserves residual-length information: for a fixed center $\mathbf a$ and any nonnegative radius $R\ge 0$, the selection-input distance between two tokens is $\|\mathbf x(\mathbf h_i)-\mathbf x(\mathbf h_j)\|_2=\|\mathbf h_i-\mathbf h_j\|_2/\max\{R,\epsilon_r\}$, whereas subtracting the fixed center $\mathbf a$ alone leaves the original-space distance $\|\mathbf h_i-\mathbf h_j\|_2$ unchanged. The useful change is the reference direction and scale at which the router compares inputs.

\subsection{Equal Loads, Different Population Organization}
\label{app:rotation}
Consider four equally likely token populations on the unit circle, with population $Z=e$ assigned a predefined specialist $e$. Their centers are $\alpha_e=e\pi/2$ for $e\in\{0,1,2,3\}$, and $\mathbf X=(\cos\Theta,\sin\Theta)$. For common concentration $\kappa>0$, define the periodic density
\begin{equation}
f_\kappa(u)=\frac{\exp(\kappa\cos u)}{D_\kappa},\qquad
D_\kappa=\int_{-\pi}^{\pi}\exp(\kappa\cos u)\,du,\qquad
p(\theta\mid Z=e)=f_\kappa(\theta-\alpha_e).
\end{equation}
This is the two-dimensional von Mises--Fisher model \citep{JMLR:v6:banerjee05a}; its marginal density is $p_\Theta(\theta)=\frac14\sum_{e=0}^3f_\kappa(\theta-\alpha_e)$. Specialist identity is a modeling premise, independent of the evaluated router, unlike the assignment-derived population means in Section~\ref{sec:theory}.

Rotate every router direction by the same angle $\phi$, with common positive row norm $\tau$ and common bias $b$:
\begin{equation}
\mathbf w_e^\phi=\tau(\cos(\alpha_e+\phi),\sin(\alpha_e+\phi)),\qquad
S_\phi(\theta)=\operatorname{Top2}_{e}
\{\sigma((\mathbf w_e^\phi)^{\mathsf T}\mathbf X)+b\}.
\end{equation}
These scores preserve the ordering of inner products. Two opposite direction pairs make Top-2 select the two positive inner products, except at zero-probability boundaries. Each expert's region spans a half-turn. The marginal density repeats every quarter-turn, giving
\begin{equation}
\Pr\{e\in S_\phi(\Theta)\}
=\int_{\alpha_e+\phi-\pi/2}^{\alpha_e+\phi+\pi/2}p_\Theta(\theta)\,d\theta
=\frac12.
\end{equation}
Each adjacent expert pair also occupies a quarter-turn with probability one quarter. Thus all rotations preserve both expert loads and expert-pair frequencies.

The probability of excluding the predefined specialist, $\mathcal R(\phi)$, nevertheless depends on orientation. Translating by each population center yields
\begin{equation}
\begin{aligned}
\mathcal R(\phi)&:=\Pr\{Z\notin S_\phi(\Theta)\}
=1-\int_{\phi-\pi/2}^{\phi+\pi/2}f_\kappa(u)\,du,\\
\mathcal R'(\phi)&=\frac{\exp(\kappa\sin\phi)-\exp(-\kappa\sin\phi)}{D_\kappa}>0,
\qquad 0<\phi<\pi.
\end{aligned}
\end{equation}
Bayes' rule gives $\Pr(Z=e\mid\mathbf X=\mathbf x)=
\exp(\kappa\mathbf u_e^{\mathsf T}\mathbf x)/\sum_j\exp(\kappa\mathbf u_j^{\mathsf T}\mathbf x)$, with $\mathbf u_e=(\cos\alpha_e,\sin\alpha_e)$. Selecting the two largest probabilities minimizes conditional exclusion probability \citep{pmlr-v119-yang20f}. The aligned linear router therefore minimizes the probability of excluding the predefined specialist. Numerical integration at $\kappa=4$ gives $\mathcal R(0)=0.00755941$ and $\mathcal R(\pi/4)=0.07121642$, with selection probability $0.5$ for every expert in both cases. The calculation isolates geometric information that balanced counts alone do not specify.

\subsection{Population Summaries and Observable Geometry}
\label{app:geometry}
Fix the input distribution and routing rule, with finite second moments. The auxiliary assignment index gives each of a token's two actual assignments half its mass:
\begin{equation}
J\mid\mathbf H\sim\operatorname{Uniform}(\mathcal A(\mathbf H)),\qquad
p_e=\Pr(J=e),\qquad
\boldsymbol\mu_e=\mathbb E[\mathbf H\mid J=e].
\label{eq:population}
\end{equation}

$p_e$ is an assignment share and $\boldsymbol\mu_e$ its token-weighted conditional population mean; sums include only $p_e>0$. Independent reference observations determine the reference mean estimates $\widetilde{\boldsymbol\mu}_e$. The expected squared summary error decomposes as
\begin{equation}
\underbrace{\mathbb E\|\mathbf H-\widetilde{\boldsymbol\mu}_J\|_2^2}_{\mathcal E_{\mathrm{pop}}}
=
\underbrace{\mathbb E\|\mathbf H-\boldsymbol\mu_J\|_2^2}_{V_{\mathrm{within}}}
+
\underbrace{\sum_e p_e\mathbb E\|\widetilde{\boldsymbol\mu}_e-\boldsymbol\mu_e\|_2^2}_{V_{\mathrm{estimate}}}.
\label{eq:summary}
\end{equation}

The expectation covers the token, assignment index, and reference estimates. The two terms measure within-population variation and mean-estimation error, respectively.
For the input distribution in Equation~\ref{eq:population}, the overall mean is $\boldsymbol\mu=\mathbb E[\mathbf H]=\sum_e p_e\boldsymbol\mu_e$. Under squared Euclidean error, it is the best common constant summary. Replacing it with the expert-specific conditional means gives
\begin{equation}
\begin{aligned}
V_{\mathrm{total}}&:=\mathbb E\|\mathbf H-\boldsymbol\mu\|_2^2,\qquad
V_{\mathrm{within}}:=\mathbb E\|\mathbf H-\boldsymbol\mu_J\|_2^2,\\
V_{\mathrm{total}}-V_{\mathrm{within}}&=V_{\mathrm{between}}
:=\sum_e p_e\|\boldsymbol\mu_e-\boldsymbol\mu\|_2^2\\
&=\frac12\sum_{e,j}p_ep_j\|\boldsymbol\mu_e-\boldsymbol\mu_j\|_2^2.
\end{aligned}
\label{eq:variance}
\end{equation}
Thus $V_{\mathrm{between}}/V_{\mathrm{total}}$, for positive total variation, is the fractional reduction in squared summary error. Combining this identity with Equation~\ref{eq:summary}, estimated means improve on the true common mean when $V_{\mathrm{estimate}}<V_{\mathrm{between}}$.

For the fixed distribution and routing rule in Equation~\ref{eq:population}, expanding $\mathbf H-\boldsymbol\mu=(\mathbf H-\boldsymbol\mu_J)+(\boldsymbol\mu_J-\boldsymbol\mu)$ gives $V_{\mathrm{total}}=V_{\mathrm{within}}+V_{\mathrm{between}}$. The cross term vanishes because $\mathbb E[\mathbf H-\boldsymbol\mu_J\mid J]=0$. To express the resulting error reduction through mean distances, use $\sum_ep_e=1$:
\begin{equation}
\begin{aligned}
V_{\mathrm{between}}
&=\sum_ep_e\|\boldsymbol\mu_e\|_2^2-
\left\|\sum_ep_e\boldsymbol\mu_e\right\|_2^2\\
&=\frac12\sum_{e,j}p_ep_j
\left(\|\boldsymbol\mu_e\|_2^2+\|\boldsymbol\mu_j\|_2^2
-2\boldsymbol\mu_e^{\mathsf T}\boldsymbol\mu_j\right)\\
&=\frac12\sum_{e,j}p_ep_j\|\boldsymbol\mu_e-\boldsymbol\mu_j\|_2^2.
\end{aligned}
\end{equation}
The same identity holds exactly on a finite input sample using its assignment shares and evaluation population means $\overline{\mathbf h}_e$, without token independence. That identity measures in-sample organization; independent evaluation inputs measure how estimated summaries describe new content.

Let independent reference data determine the random reference mean estimates $\{\widetilde{\boldsymbol\mu}_e\}$ for the same populations. Expand the evaluation error around each true conditional mean:
\begin{equation}
\begin{aligned}
\mathbb E\|\mathbf H-\widetilde{\boldsymbol\mu}_J\|_2^2
&=\mathbb E\|\mathbf H-\boldsymbol\mu_J\|_2^2
+\mathbb E\|\boldsymbol\mu_J-\widetilde{\boldsymbol\mu}_J\|_2^2\\
&\quad+2\mathbb E[(\mathbf H-\boldsymbol\mu_J)^{\mathsf T}
(\boldsymbol\mu_J-\widetilde{\boldsymbol\mu}_J)].
\end{aligned}
\end{equation}
Independence of reference and evaluation data implies
$\mathbb E[\mathbf H-\boldsymbol\mu_J\mid J,\{\widetilde{\boldsymbol\mu}_e\}]=0$, so the cross term vanishes. Averaging the final squared term over expert probabilities yields Equation~\ref{eq:summary}. In particular, each true conditional mean minimizes error among constant summaries of its fixed expert population.

Assume at least two experts have positive assignment probability and every such expert has a nonzero mean. Set $\nu_e=\|\boldsymbol\mu_e\|_2$, $\nu_{\min}=\min_e\nu_e$, $d_{ej}=1-\boldsymbol\mu_e^{\mathsf T}\boldsymbol\mu_j/(\nu_e\nu_j)$, and $d_e=\min_{j\ne e}d_{ej}$. The distance expansion
\begin{equation}
\|\boldsymbol\mu_e-\boldsymbol\mu_j\|_2^2
=(\nu_e-\nu_j)^2+2\nu_e\nu_jd_{ej}
\end{equation}
and nonnegativity give
\begin{equation}
V_{\mathrm{between}}\ge\nu_{\min}^2\sum_{e\ne j}p_ep_jd_{ej}
\ge\nu_{\min}^2\sum_ep_e(1-p_e)d_e.
\end{equation}
For positive $V_{\mathrm{total}}$, the fractional reduction in squared summary error therefore satisfies
\begin{equation}
\frac{V_{\mathrm{between}}}{V_{\mathrm{total}}}
\ge \frac{\nu_{\min}^2}{V_{\mathrm{total}}}
\sum_ep_e(1-p_e)d_e.
\end{equation}
Nearest cosine distances give a lower bound on the error reduction when combined with mean lengths, assignment weights, and input scale. A small minimum mean length weakens this bound even when the directions are separated. Unweighted cosine averages alone cannot rank within-population error across routers; the complete variance ratio measures fractional reduction in squared summary error.

\subsection{EMA Error, Drift, and Observation Weights}
\label{app:ema}
For the single-expert calculations below, suppress the expert index; it is restored when comparing population centers and target directions. Index $r$ over nonempty processed training intervals for the expert. In the stationary model of Section~\ref{sec:theory}, $\boldsymbol\mu$ is both the token-weighted population mean and the expected nonempty processed-interval population mean. Subtract $\boldsymbol\mu$ from Equation~\ref{eq:ema} and let $\mathbf e_0=\mathbf c_0-\boldsymbol\mu$. Recursive substitution yields
\begin{equation}
\mathbf c_r-\boldsymbol\mu
=\beta^r\mathbf e_0+(1-\beta)\sum_{s=1}^r\beta^{r-s}\boldsymbol\varepsilon_s.
\end{equation}
Fixed initialization and zero-mean, uncorrelated observations across nonempty processed intervals remove all cross terms. With equal noise variance $S$,
\begin{equation}
\begin{aligned}
\mathbb E\|\mathbf c_r-\boldsymbol\mu\|_2^2
&=\beta^{2r}\|\mathbf e_0\|_2^2+(1-\beta)^2S\sum_{s=1}^r\beta^{2(r-s)}\\
&=\beta^{2r}\|\mathbf e_0\|_2^2+S\frac{1-\beta}{1+\beta}(1-\beta^{2r}).
\end{aligned}
\label{eq:emaerror}
\end{equation}
Applying these estimators to independent new tokens and averaging by expert shares gives Equation~\ref{eq:emabenefit}.

Let $\boldsymbol\mu_r=\boldsymbol\mu_0+r\mathbf v$, retaining the noise assumptions above across nonempty processed intervals. For error against the current mean, $\mathbf e_r=\mathbf c_r-\boldsymbol\mu_r$, subtraction gives $\mathbf e_r=\beta\mathbf e_{r-1}-\beta\mathbf v+(1-\beta)\boldsymbol\varepsilon_r$. Expanding this recurrence gives
\begin{equation}
\mathbb E\|\mathbf e_r\|_2^2
=\left\|\beta^r\mathbf e_0-\frac{\beta(1-\beta^r)}{1-\beta}\mathbf v\right\|_2^2
+S\frac{1-\beta}{1+\beta}(1-\beta^{2r}).
\end{equation}
Taking the limit gives
\begin{equation}
\lim_{r\to\infty}\mathbb E\|\mathbf c_r-\boldsymbol\mu_r\|_2^2
=\frac{1-\beta}{1+\beta}S+\frac{\beta^2}{(1-\beta)^2}\|\mathbf v\|_2^2.
\label{eq:drift}
\end{equation}
The terms represent retained noise and tracking lag; $\mathbf v$ is the mean's change per nonempty processed observation. For $S>0$ and $0<\beta<1$, comparison with the current nonempty processed-interval population mean yields
\begin{equation}
\lim_{r\to\infty}\mathbb E\|\mathbf e_r\|_2^2<S
\quad\Longleftrightarrow\quad
\frac{\|\mathbf v\|_2}{\sqrt S}<
(1-\beta)\sqrt{\frac{2}{\beta(1+\beta)}}.
\end{equation}
At GGLR's $\beta=0.99$, the noise coefficient is $1/199$ and the current-mean lag is $99\mathbf v$. Predicting the next nonempty observation's mean changes the lag to $100\mathbf v$. These coefficients follow from the configured momentum; actual noise and drift must be measured to evaluate the tradeoff during training.

Correlated observations across nonempty processed intervals change the amount of removable noise. For stationary zero-mean noise around a fixed mean, define $\gamma_k=\mathbb E[\boldsymbol\varepsilon_r^{\mathsf T}\boldsymbol\varepsilon_{r-k}]$ and assume $\sum_{k=0}^{\infty}|\gamma_k|<\infty$. Taking the long-run limit and grouping squared-noise terms by lag gives the steady-state EMA noise variance
\begin{equation}
V_{\mathrm{EMA,noise}}=
\frac{1-\beta}{1+\beta}\left(\gamma_0+
2\sum_{k=1}^{\infty}\beta^k\gamma_k\right).
\end{equation}
Zero lag contributes once and positive lags twice. $\gamma_0$ is the single-observation total noise variance. The $1/199$ factor at $\beta=0.99$ is recovered when all nonzero-lag covariances vanish; measured temporal correlations provide the corresponding correction.

GGLR assigns the same new-observation coefficient to every nonempty processed-interval population mean, rather than equal weight to every historical token. Conditional on positive counts $n_1,\ldots,n_r$, assume independent observations containing independent, identically distributed population tokens with covariance $\boldsymbol\Sigma=\operatorname{Cov}(\mathbf H\mid J=e)$. For fixed initialization,
\begin{equation}
\operatorname{Cov}(\mathbf c_r\mid n_1,\ldots,n_r)
=(1-\beta)^2\sum_{s=1}^r\frac{\beta^{2(r-s)}}{n_s}\boldsymbol\Sigma.
\end{equation}
Counts determine the precision of each observed mean. More generally, after initialization effects vanish, the stationary EMA expectation equals $\mathbb E[\mathbf m]$. If observation content and count covary, weighting by tokens gives a different population mean:
\begin{equation}
\boldsymbol\mu_{\mathrm{token}}
=\frac{\mathbb E[n\mathbf m]}{\mathbb E[n]}
=\mathbb E[\mathbf m]+\frac{\operatorname{Cov}(n,\mathbf m)}{\mathbb E[n]}.
\end{equation}
The covariance vector contains count/mean-coordinate covariances. The main unbiased-observation model assumes the two population means agree. Any offset between these population means contributes a squared bias to the mean-estimation term in Equation~\ref{eq:summary}; evaluating EMA therefore requires specifying the mean estimate's weighting.

Normalization translates raw estimation error into directional error. For nonzero $\mathbf c$ and $\boldsymbol\mu$, insert $\mathbf c/\|\boldsymbol\mu\|_2$ and apply the triangle inequality:
\begin{equation}
\begin{aligned}
\left\|\frac{\mathbf c}{\|\mathbf c\|_2}-\frac{\boldsymbol\mu}{\|\boldsymbol\mu\|_2}\right\|_2
&\le
\left\|\frac{\mathbf c}{\|\mathbf c\|_2}-\frac{\mathbf c}{\|\boldsymbol\mu\|_2}\right\|_2
+\frac{\|\mathbf c-\boldsymbol\mu\|_2}{\|\boldsymbol\mu\|_2}\\
&=\frac{\bigl|\|\boldsymbol\mu\|_2-\|\mathbf c\|_2\bigr|}{\|\boldsymbol\mu\|_2}
+\frac{\|\mathbf c-\boldsymbol\mu\|_2}{\|\boldsymbol\mu\|_2}\\
&\le\frac{2\|\mathbf c-\boldsymbol\mu\|_2}{\|\boldsymbol\mu\|_2}.
\end{aligned}
\label{eq:direction}
\end{equation}
The last step uses the reverse-triangle inequality. Mean length controls error amplification, so estimation measurements should retain it when opposing input directions largely cancel.

For all $E$ expert populations with positive probability, let $\mathbf a=E^{-1}\sum_e\mathbf c_e$ and $\mathbf a^*=E^{-1}\sum_e\boldsymbol\mu_e$. These centers weight experts equally, whereas the overall input mean $\boldsymbol\mu=\sum_e p_e\boldsymbol\mu_e$ in Appendix~\ref{app:geometry} is assignment-weighted. With time indices omitted, write $\mathbf T_e$ for the target direction. Apply Equation~\ref{eq:direction} to their nonzero centered residuals and use the triangle inequality to obtain
\begin{equation}
\left\|\mathbf T_e-\frac{\boldsymbol\mu_e-\mathbf a^*}{\|\boldsymbol\mu_e-\mathbf a^*\|_2}\right\|_2
\le\frac{2\bigl(\|\mathbf c_e-\boldsymbol\mu_e\|_2+\|\mathbf a-\mathbf a^*\|_2\bigr)}{\|\boldsymbol\mu_e-\mathbf a^*\|_2}.
\label{eq:centereddirection}
\end{equation}
If $\boldsymbol\delta_e=\mathbf c_e-\boldsymbol\mu_e$, Jensen's inequality bounds the expected squared center estimation error by $\mathbb E\|\mathbf a-\mathbf a^*\|_2^2\le E^{-1}\sum_e\mathbb E\|\boldsymbol\delta_e\|_2^2$, without independence between experts. Combined with Equation~\ref{eq:centereddirection}, each target-direction error is controlled by both the individual mean error $\|\mathbf c_e-\boldsymbol\mu_e\|_2$ and the center error $\|\mathbf a-\mathbf a^*\|_2$, inversely scaled by the nonzero true centered-residual norm $\|\boldsymbol\mu_e-\mathbf a^*\|_2$.

The population radius is also stable under errors in the means. Let $R^*=(E^{-1}\sum_e\|\boldsymbol\mu_e-\mathbf a^*\|_2^2)^{1/2}$. The reverse-triangle inequality for the centered matrix and contraction under centering give
\begin{equation}
|R-R^*|\le\left(\frac1E\sum_e\|\boldsymbol\delta_e-(\mathbf a-\mathbf a^*)\|_2^2\right)^{1/2}
\le\left(\frac1E\sum_e\|\boldsymbol\delta_e\|_2^2\right)^{1/2}.
\end{equation}
Write $\rho=\max\{R,\epsilon_r\}$ and $\rho^*=\max\{R^*,\epsilon_r\}$. Comparing the same token in estimated and true coordinates yields
\begin{equation}
\left\|\frac{\mathbf h-\mathbf a}{\rho}-\frac{\mathbf h-\mathbf a^*}{\rho^*}\right\|_2
\le\frac{\|\mathbf a-\mathbf a^*\|_2}{\rho}
+\frac{\|\mathbf h-\mathbf a^*\|_2\,|\rho-\rho^*|}{\rho\rho^*}.
\label{eq:queryerror}
\end{equation}
Since the clamp is 1-Lipschitz, $|\rho-\rho^*|\le|R-R^*|$. Because the logistic sigmoid has maximum derivative $1/4$, for a fixed learned row the corresponding selection affinity error is at most $\|\mathbf w_e\|_2/4$ times the right-hand side of Equation~\ref{eq:queryerror}. With fixed biases, a true-coordinate second--third score gap exceeding twice the largest such error preserves the selected Top-2 set.

\subsection{Algebraic Decomposition of GGLR}
\label{app:direct}
Let $\tau = 0, 1, 2, \ldots$ index processed training intervals after first-microbatch bootstrap, where $\tau = 0$ denotes the post-bootstrap state. At the end of interval $\tau$, let $\mathbf T^{(\tau)}$ be the target-direction matrix $\mathbf T_\tau$ from Equation~\ref{eq:target} and $\mathbf W^{(\tau)}$ be the stored router state, with initial states $\mathbf W^{(0)}$ and $\mathbf T^{(0)}$.

Consider a contiguous window of $k$ processed intervals $\tau = \tau_0 + 1, \ldots, \tau_0 + k$ on which Equation~\ref{eq:direct} executes at every interval. Assume adjacent targets match across consecutive intervals, so that $\mathbf T_s^{\mathrm{pre}} = \mathbf T_{s-1}^{\mathrm{post}}$ for $s = 1, \ldots, k$, with $\mathbf T_0 = \mathbf T_0^{\mathrm{post}} = \mathbf T^{(\tau_0)}$ and $\mathbf T_s = \mathbf T_s^{\mathrm{post}}$. Using the local starting stored router matrix $\mathbf W_0^{\mathrm{ideal}} = \mathbf W^{(\tau_0)}$, target path $\{\mathbf T_s\}_{s=1}^{k}$, and window task-optimizer displacements $\{\mathbf D_s^{\mathrm{win}}\}_{s=1}^{k}$, define the local ideal real-arithmetic recurrence by
\begin{equation}
\mathbf W_s^{\mathrm{ideal}}
= \mathbf W_{s-1}^{\mathrm{ideal}}
+ (1-\lambda)\mathbf D_s^{\mathrm{win}}
+ \lambda(\mathbf T_s - \mathbf T_{s-1}),
\qquad
s = 1, \ldots, k.
\end{equation}
Because successive target-direction differences telescope in real arithmetic along this window, for any $0 \le m_{\mathrm{win}} \le k$ we have
\begin{equation}
\begin{aligned}
\mathbf W_{m_{\mathrm{win}}}^{\mathrm{ideal}}
&=\mathbf W_0^{\mathrm{ideal}}+(1-\lambda)\sum_{s=1}^{m_{\mathrm{win}}}\mathbf D_s^{\mathrm{win}}
+\lambda\sum_{s=1}^{m_{\mathrm{win}}}(\mathbf T_s-\mathbf T_{s-1})\\
&=\mathbf W_0^{\mathrm{ideal}}+(1-\lambda)\sum_{s=1}^{m_{\mathrm{win}}}\mathbf D_s^{\mathrm{win}}
+\lambda(\mathbf T_{m_{\mathrm{win}}}-\mathbf T_0).
\end{aligned}
\end{equation}
For $0\le\lambda<1$, define $\mathbf U_{m_{\mathrm{win}}}^{\mathrm{ideal}}=(\mathbf W_0^{\mathrm{ideal}}-\lambda\mathbf T_0)/(1-\lambda)+\sum_{s=1}^{m_{\mathrm{win}}}\mathbf D_s^{\mathrm{win}}$. Then
\begin{equation}
\mathbf W_{m_{\mathrm{win}}}^{\mathrm{ideal}}=(1-\lambda)\mathbf U_{m_{\mathrm{win}}}^{\mathrm{ideal}}+\lambda\mathbf T_{m_{\mathrm{win}}}.
\label{eq:decomposition}
\end{equation}
Thus $\mathbf U_{m_{\mathrm{win}}}^{\mathrm{ideal}}$ is an algebraic reparameterization of the local real-arithmetic recurrence. Its inner-product contribution and the target-direction matrix's contribution add before sigmoid; selection bias enters afterward.
For any fixed target-direction matrix $\mathbf T$ and desired matrix $\mathbf W^\star$, the choice $\mathbf U^\star=(\mathbf W^\star-\lambda\mathbf T)/(1-\lambda)$ satisfies $(1-\lambda)\mathbf U^\star+\lambda\mathbf T=\mathbf W^\star$. The decomposition preserves the algebraic set of representable router matrices. GGLR guides parameter changes through target-direction matrix displacements while retaining this algebraic freedom; the actual optimizer determines which weights are reached.

The implementation evaluates Equation~\ref{eq:direct} in 32-bit floating-point arithmetic (FP32) and converts the result back to the router's weight storage type. Let $\tau_1 < \tau_2 < \cdots < \tau_m$ be the processed-interval indices on which the direct router update executes, indexed by $j = 1, \ldots, m$. Let $\mathbf W_0^{\mathrm{exec}} = \mathbf W^{(0)}$, $\mathbf W_j^{\mathrm{exec}} = \mathbf W^{(\tau_j)}$, and $\mathbf D_j^{\mathrm{exec}} = \mathbf W_j^{\mathrm{opt}} - \mathbf W_{j-1}^{\mathrm{exec}}$. Let $\mathbf T_j^{\mathrm{pre}}$ and $\mathbf T_j^{\mathrm{post}}$ be the target-direction matrices before and after the EMA update on interval $\tau_j$. Because skipped intervening intervals still advance the EMA state, $\mathbf T_j^{\mathrm{pre}}$ need not equal $\mathbf T_{j-1}^{\mathrm{post}}$. Define the per-step rounding residual by
\begin{equation}
\boldsymbol\rho_j = (\mathbf W_j^{\mathrm{exec}}-\mathbf W_{j-1}^{\mathrm{exec}}) - \bigl[(1-\lambda)\mathbf D_j^{\mathrm{exec}}+\lambda(\mathbf T_j^{\mathrm{post}}-\mathbf T_j^{\mathrm{pre}})\bigr].
\end{equation}
Summing over $j=1,\ldots,m$ yields
\begin{equation}
\mathbf W_m^{\mathrm{exec}}=\mathbf W_0^{\mathrm{exec}}+(1-\lambda)\sum_{j=1}^{m}\mathbf D_j^{\mathrm{exec}}
+\lambda\sum_{j=1}^{m}\bigl(\mathbf T_j^{\mathrm{post}}-\mathbf T_j^{\mathrm{pre}}\bigr)
+\sum_{j=1}^{m}\boldsymbol\rho_j.
\end{equation}
Here $\sum_{j=1}^{m}\boldsymbol\rho_j$ captures only FP32 arithmetic and weight-storage rounding across executed steps, whereas target-direction changes during skipped intervals are omitted from the geometric sum. When no steps are skipped and adjacent targets match ($\tau_j = \tau_{j-1}+1$ and $\mathbf T_j^{\mathrm{pre}}=\mathbf T_{j-1}^{\mathrm{post}}$ for all $j\ge 2$), the geometric sum telescopes to $\lambda(\mathbf T_m^{\mathrm{post}}-\mathbf T_1^{\mathrm{pre}})$; with skipped steps, telescoping is not guaranteed in general.

Under the ideal unit-norm row assumption on an uninterrupted window with matching adjacent targets, the local real-arithmetic net geometric displacement $\lambda(\mathbf T_{m_{\mathrm{win}}}[e,:] - \mathbf T_0[e,:])$ has Euclidean norm at most $2\lambda$ for every expert $e$ and vanishes when $\mathbf T_{m_{\mathrm{win}}}[e,:] = \mathbf T_0[e,:]$. When optimizer steps are skipped, the executed geometric sum $\lambda\sum_{j=1}^{m}(\mathbf T_j^{\mathrm{post}}[e,:]-\mathbf T_j^{\mathrm{pre}}[e,:])$ does not generally telescope and need not obey this $2\lambda$ bound.

To illustrate how target-direction changes update routing scores in two dimensions, suppose two reference directions turn from horizontal to vertical. Initially, the unit target directions and router rows are $\mathbf w_1=(1,0)$ and $\mathbf w_2=(-1,0)$; the updated target directions are $\mathbf u_1^+=(0,1)$ and $\mathbf u_2^+=(0,-1)$. With zero task-optimizer displacement, mixing coefficient $\lambda=0.5$, and equal selection biases, Equation~\ref{eq:direct} gives $\mathbf w_1^+=(1,0)+0.5((0,1)-(1,0))=(0.5,0.5)$ and $\mathbf w_2^+=(-0.5,-0.5)$. For a new upward input $\mathbf x=(0,1)$, the pre-sigmoid linear scores $\mathbf w_e^{\mathsf T}\mathbf x$ change from $(0,0)$ before the geometric update (score gap $0$) to $(0.5,-0.5)$ after the update (score gap $1.0$), while a downward input $(0,-1)$ reverses the two scores.

\section{Reproducibility Details}
\label{app:repro}
\subsection{Complete Training Procedure}
\label{app:algorithm}
Algorithm~\ref{alg:gglr} gives one GGLR processed training interval. Before the first interval of a fresh run, the trainer saves the RNG states and routes the first real microbatch without gradients. Each expert's initial reference is set to its assigned-input mean if observed on that microbatch, or to its original router row otherwise. The trainer then subtracts the equally weighted mean of all resulting references, normalizes each centered row, and initializes all router weight rows from these target directions. Finally, it restores the RNG states and replays that same microbatch. On each processed interval, it accumulates assignments across all gradient-accumulation microbatches, all-reduces their raw-input sums and counts, updates each nonempty expert's EMA mean once while leaving empty experts unchanged, and clips gradients. Only when \texttt{skip\_nan\_inf} is enabled does the trainer test the primary norm returned by gradient clipping and, if an external decoupled auxiliary gradient stream is enabled, the returned auxiliary clipping norm. If \texttt{skip\_nan\_inf} is enabled and any tested norm is non-finite, the trainer retains the EMA update and skips the task optimizer, selection-bias update, and direct router writeback. Otherwise, it applies the task optimizer, updates selection biases, forms the updated target-direction matrix from the updated EMA means, and applies the direct router writeback. After either branch, the learning-rate scheduler steps on every training loop.

\subsection{Geometry of Linear Scores}
Consider nearest-neighbor selection for a query $\mathbf x\in\mathbb R^d$ and references $\{\mathbf z_j\}_{j=1}^n$. For any distance $D$ and strictly decreasing function $f$, the scores $s_j(\mathbf x)=f(D(\mathbf x,\mathbf z_j))$ satisfy $\arg\max_j s_j(\mathbf x)=\arg\min_j D(\mathbf x,\mathbf z_j)$, giving ranking equivalence including tied optima.

For squared Euclidean distance,
\begin{equation}
\|\mathbf x-\mathbf z_j\|_2^2=\|\mathbf x\|_2^2-2\mathbf z_j^{\mathsf T}\mathbf x+\|\mathbf z_j\|_2^2.
\end{equation}
The affine score with row $\boldsymbol\omega_j=2\mathbf z_j$ and intercept $\eta_j=-\|\mathbf z_j\|_2^2$ is therefore $s_j(\mathbf x)=\boldsymbol\omega_j^{\mathsf T}\mathbf x+\eta_j=\|\mathbf x\|_2^2-D(\mathbf x,\mathbf z_j)$. Stacking these rows and intercepts exactly realizes the squared-Euclidean ranking. A purely linear map omits $\eta_j$ and has this property only when all reference norms are equal. The distance-derived intercept is fixed by reference geometry; the separately updated bias in Equation~\ref{eq:routing} instead changes selection to regulate load.

For nonzero vectors, write $\widehat{\mathbf x}=\mathbf x/\|\mathbf x\|_2$ and $\widehat{\mathbf z}_j=\mathbf z_j/\|\mathbf z_j\|_2$. Cosine distance and similarity satisfy
\begin{equation}
D_{\cos}(\mathbf x,\mathbf z_j)=1-\widehat{\mathbf z}_j^{\mathsf T}\widehat{\mathbf x},
\qquad s_j^{\cos}(\mathbf x)=\widehat{\mathbf z}_j^{\mathsf T}\widehat{\mathbf x}.
\end{equation}
Unit reference directions can thus serve as linear weight rows for cosine ranking. GGLR uses each expert's EMA population mean as a one-vector summary and its centered unit direction as a target direction. Replacing the complete assigned-input multiset with its mean discards within-population variation, while the learned router rows retain task-dependent direction and scale beyond that summary.

\subsection{Training and Evaluation Details}
The configuration uses root mean square normalization (RMSNorm) and rotary position embeddings (RoPE) \citep{zhang2019rootmeansquarelayer,su2023roformerenhancedtransformerrotary}.
\begin{table}[H]
\centering
\caption{Configuration of the controlled five-method comparison. All methods share the architecture and training settings. The GGLR rows specify the selected method's additional settings.}
\label{tab:setup}
\begin{tabular}{ll}
\toprule
Setting & Value\\
\midrule
Total parameters / MoE layers & 1,785,496,576 / 16\\
Parameters excluding shared embedding & 1,653,113,856\\
Hidden width / expert intermediate width & 1,024 / 1,024\\
Query heads / key-value heads & 16 / 4\\
Head dimension & 64\\
RMSNorm epsilon & $10^{-6}$\\
RoPE base & 10,000\\
Configured maximum positions & 32,768\\
Vocabulary size & 129,280\\
Routed experts / selected per token & 32 / 2\\
\midrule
Training steps / sequence length & 63,579 / 4,096\\
Effective global batch & 384 sequences\\
Hardware / parameter storage & \shortstack[l]{Eight H100 graphics processing units /\\ BF16 (model configuration)}\\
Per-device microbatch / accumulation & 24 sequences / 2 microbatches\\
Optimizer groups & Muon and AdamW; router matrices use Muon\\
Peak learning rate / weight decay & 0.000713 / 0.1\\
Muon momentum & 0.95\\
Learning-rate warmup & 1,000 steps, followed by a constant peak rate\\
Final learning-rate decay & Linear over the final 10\%, to 10\% of peak\\
\midrule
GGLR EMA retention coefficient & 0.99\\
GGLR mixing coefficient & 0.5\\
GGLR initialization & First-real-microbatch means and replay\\
GGLR selection input & Centered and scaled by population radius\\
GGLR gain input & Unit-normalized original hidden state\\
GGLR selection-bias step & 0.001\\
\end{tabular}
\end{table}

All five methods use a decoder-only Transformer with a Mixtral-style block structure \citep{jiang2024mixtralexperts}. Each block applies RMSNorm before attention and before its MoE sublayer, with a residual connection around each sublayer. A final RMSNorm precedes the language-model output projection. RMSNorm uses learned gains without additive offsets \citep{zhang2019rootmeansquarelayer}. Every block contains routed experts, with no dense-only blocks or shared experts.

Attention uses grouped-query attention (GQA), with four query heads sharing each key--value head pair. Queries and keys receive RoPE \citep{su2023roformerenhancedtransformerrotary}. Attention is fully causal across the input sequence, with no sliding-window restriction or query/key normalization. Table~\ref{tab:setup} lists the RoPE base and configured maximum position count separately from the 4,096-token training sequence length.

Each expert uses a Swish-gated linear unit (SwiGLU) feedforward network with separate gate and value projections. A sigmoid linear unit activates the gate, whose elementwise product with the value branch is projected back to the hidden width. The expert intermediate width in Table~\ref{tab:setup} denotes the width of each branch. Attention, expert, and language-model output projections have no additive biases. Input token embeddings and the language-model output projection share weights.

Restored checkpoints resume from their saved routing state; otherwise GGLR runs the first-microbatch bootstrap and replay of Appendix~\ref{app:algorithm} before the first processed interval. Each processed interval's two accumulation microbatches contribute to one cross-rank EMA update, including when the optimizer step is skipped.

EMA population means, population center/radius calculations, geometric-update arithmetic, sigmoid, and selected-score division use FP32, while the model configuration specifies bfloat16 (BF16) for router storage. Selection inputs and unit gain inputs are cast to the hidden-state data type before the learned projection.

Both the shared-radius floor and the unit-input normalization floor are $10^{-8}$. Assuming nonzero centered EMA population means, target directions divide these rows by their norms without a floor, and selected gains divide by their selected sum without the radius or bias.

AdamW groups use momentum coefficients $(0.9,0.95)$ and numerical-stability constant $\epsilon=10^{-15}$; router matrices use Muon.

The fixed \href{https://huggingface.co/datasets/B4RryG/charlie-moe-nemotroncc-d004}{training and held-out shard manifests} (2,646 training shards and 42 held-out shards) record the exact input file order. They are built from the public Hugging Face dataset \url{https://huggingface.co/datasets/nvidia/Nemotron-CC-v2} \citep{nvidia2025nvidianemotronnano2}: a file ordering randomized with a fixed seed supplies 176 complete Parquet files totaling 201,645,377,529 bytes and 172,428,988 document rows. Offline preprocessing deterministically assigns each document to one of 64 groups using its source-file path, row index, document identifier, and a fixed preprocessing seed; groups are ordered with the same fixed seed, the first group is held out, and documents are shuffled within each group using group-derived seeds. Because downloads used mutable \texttt{main}-branch URLs, the upstream revision at download time was not recorded; as of September 18, 2026 (PDT), the repository's last observable revision was \texttt{2669787c66d18601c0e91167fd520be6c1245865} (last modified July 7, 2026 PDT), which cannot be assumed identical to the downloaded revision.

Training and Nemotron-CC-v2 evaluation construct \path{LlamaTokenizerFast} from the \path{deepseek-ai/DeepSeek-V3-0324} tokenizer files, with automatic special-token insertion disabled. Document token streams are concatenated without added boundary tokens and cut into 4,096-token sequences, so a sequence can span documents. The held-out manifest defines the evaluation source; the reported measurements consume a fixed sample from it rather than the entire held-out corpus.

All learned baselines receive the MoE input after the model's multilayer perceptron (MLP) normalization, before any router-specific transformation. Auxiliary-loss balancing implements learned Top-2 dispatch with the SonicMoE library and adds the Switch load-balancing objective with coefficient 0.01 \citep{fedus2022switchtransformersscalingtrillion}. It adds the ST-MoE router z-loss \citep{zoph2022stmoedesigningstabletransferable}, the mean squared log-sum-exp of expert logits, with coefficient 0.001. Auxiliary terms are averaged across contributing MoE layers. This baseline uses neither persistent selection biases nor centroid updates.

For both LFB configurations, define the affinity $s_e(\mathbf h)=\sigma(\mathbf w_e^{\mathsf T}\mathbf h)$ on that original MoE input, without router-specific unit normalization. Selection takes the two largest $s_e(\mathbf h)+b_e$. Original LFB uses $g_e=s_e$ for selected experts, following the original formulation \citep{wang2024auxiliarylossfreeloadbalancingstrategy}; LFB + gain normalization uses $g_e=s_e/\sum_{j\in\mathcal A(\mathbf h)}s_j$. Both update selection-only biases once per optimizer step with sign-update coefficient 0.001 and add no balancing objective.

Online K-means uses centroids $\mathbf k_e$ with unit directions $\widehat{\mathbf k}_e$ to compute affinities $s_e(\mathbf h)=\widehat{\mathbf k}_e^{\mathsf T}\widehat{\mathbf h}$. It selects the experts with the largest $s_e+b_e$, and combines their outputs with $g_e=\exp(s_e)/\sum_{j\in\mathcal A(\mathbf h)}\exp(s_j)$. Its stored centroids are raw assigned-input means updated with momentum 0.99 after each training microbatch, using globally aggregated sums and counts. Bias updates occur once per optimizer step with coefficient 0.001. Its selector has no trainable router rows. GGLR instead aggregates all accumulation microbatches before one EMA population mean update per processed training interval and uses the learned selection and gain inputs in Algorithm~\ref{alg:gglr}.

Global-batch LBL uses the Auxiliary-loss balancing architecture and z-loss but computes the Switch load-balancing objective from globally aggregated assignment frequencies across ranks. Original LFB + SimBal initializes router rows via QR decomposition to near-orthogonality (maximum FP32 Gram-matrix error $7.15\times 10^{-7}$) and adds the SimBal Gram-matrix orthogonality penalty with coefficient $0.1$ \citep{omi2025loadbalancingmixtureexperts}. It retains Original LFB sigmoid affinities, unnormalized output gains, and sign-bias updates ($\alpha=0.001$). AC, previous-layer MAD \citep{ICLR2025_854a9ab0} groups tokens by previous-layer Top-1 expert assignments and computes rank-local microbatch feature dispersion weights with stability floor $10^{-4}$, $10\times$ upper clipping, and mean-one normalization across occupied experts. It pairs this rescaling with the Switch auxiliary loss (coefficient $0.01$) and no selection biases. Because these dispersion weights depend on full microbatch statistics across sequence positions, AC's evaluation is batch-dependent rather than strictly token-causal.

In the Run-A component ablations (Table~\ref{tab:rebuttal-ablation}), GGLR w/o Geometric Update retains input centering, shared-radius scaling, first-microbatch EMA population mean bootstrap, router initialization, and the $(1-\lambda)=0.5$ task-optimizer displacement scaling on executed intervals, updating $\mathbf W_{\mathrm{post}}=\mathbf W_{\mathrm{pre}}+0.5(\mathbf W^{\mathrm{opt}}-\mathbf W_{\mathrm{pre}})$ and omitting only the target-direction difference $\lambda(\mathbf T^{\mathrm{post}}-\mathbf T^{\mathrm{pre}})$. No Centroid routes with unit-normalized inputs $\widehat{\mathbf h}$ in place of $\mathbf x(\mathbf h)$ while retaining EMA population mean updates and the geometric router update. The Run-A coefficient ablations vary either the mixing coefficient $\lambda\in\{0.25,0.5,0.75\}$ in Equation~\ref{eq:direct} (which weights both $\lambda(\mathbf T^{\mathrm{post}}-\mathbf T^{\mathrm{pre}})$ and $(1-\lambda)(\mathbf W^{\mathrm{opt}}-\mathbf W_{\mathrm{pre}})$ on executed intervals) or the EMA retention coefficient $\beta\in\{0,0.5,0.99\}$ in Equation~\ref{eq:ema}.

The shared validation protocol evaluates each checkpoint at training step 63,579 with eight ranks, each processing 48 sequences per forward batch for 64 batches, giving 100,638,720 shifted next-token targets with gradients and routing-state updates disabled. Global load and source association aggregate actual assignments over this sample, while window measures use complete 65,536-token windows and discard incomplete terminal windows. This 64-batch, 100,638,720-target protocol is used for all eight Run-A methods, the Run-A ablations, and the Run-B and Run-C training repetitions of Original LFB, LFB + gain normalization, and GGLR. Separately, for the five core methods only, the raw-input geometry probe samples 8,192 positions without replacement from the first three global validation sequences using a fixed sampling seed; positions are fixed across methods and layers, each model supplies its own raw hidden states and actual Top-2 memberships, means are computed only for experts with assigned samples, and probe sizes are global sample counts rather than per-batch caps.

Zero-shot downstream evaluation (Table~\ref{tab:rebuttal-downstream}) tests step-63,579 checkpoints on HellaSwag (10,042 examples), PIQA (1,838), ARC-Easy (2,376), ARC-Challenge (1,172), and SST-2 (872), reporting raw accuracy (\texttt{acc,none}) as percentages. Each checkpoint's accuracy is averaged over three shared evaluation seeds. Table~\ref{tab:rebuttal-downstream} reports all eight methods on the shared training seed (Run~A) in the top block and separately reports the equal-weight mean across three matched training seeds (Runs~A, B, and~C) for GGLR, Original LFB, and LFB + gain normalization in the bottom block.

On SST-2 (872 examples), GGLR's evaluation-averaged accuracies are 50.459\% (Run~A), 53.784\% (Run~B), and 49.197\% (Run~C), giving the equal-weight mean of 51.147\% in Table~\ref{tab:rebuttal-downstream}. For comparison, Online K-means records 51.032\% on Run~A.

\begin{figure}[H]
\centering
\includegraphics[width=\linewidth]{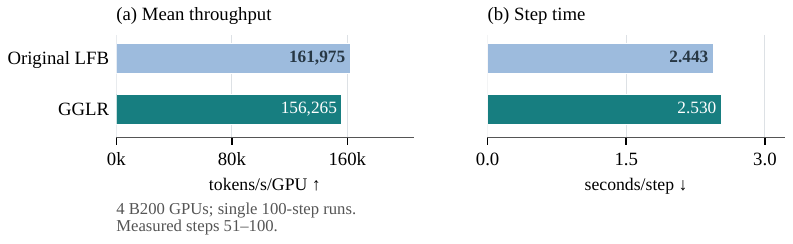}
\caption{\textbf{Training throughput and step time on B200 GPUs.} Measured over steps 51--100 in single 100-step runs (shared Run-B training seed) using 4 B200 GPUs per run on separate physical nodes. Panel (a) shows mean throughput (tokens/s/GPU; higher is better) and panel (b) shows mean step time (seconds/step; lower is better). GGLR throughput is 3.53\% lower than Original LFB.}
\label{fig:rebuttal-efficiency}
\end{figure}

For runtime efficiency (Figure~\ref{fig:rebuttal-efficiency}), GGLR fuses the pointwise input transformations for $\mathbf x(\mathbf h)$ and $\widehat{\mathbf h}$ into one kernel followed by two separate $32\times 1{,}024$ router projections. The additional projection performs 32,768 multiplications and 32,736 additions (65,504 exact operations), or 65,536 FLOPs per token per layer under the standard $2Ed$ matrix-vector convention. Under the same $2mn$ convention, the two activated SwiGLU experts' six $1{,}024\times 1{,}024$ linear projections require 12,582,912 FLOPs during the forward pass, making the additional projection 0.5208\% of the activated-expert linear forward compute (excluding normalization, routing reductions, backward passes, and communication). End-to-end training speed was measured in separate 100-step runs under the shared Run-B training seed using 4 B200 GPUs per run on different physical nodes, with per-GPU microbatch 24, gradient accumulation 4, global batch 384 sequences, and checkpointing and profiling disabled. Averaging logged throughput over steps 51--100 and dividing the elapsed wall-clock time between steps 50 and 100 by 50 yields 156,265.08 tokens/s/GPU (2.530 s/step) for GGLR and 161,974.84 tokens/s/GPU (2.443 s/step) for Original LFB.

Each public model uses its native tokenizer and its own 8,192-row input sample. Coordinates and token identities are not shared across models. Statistics of evaluation population means retain the first two recorded expert indices per token from native Top-6 selection in DeepSeek and Top-8 selection in MiniMax. They cover all 43 DeepSeek MoE layers and all 62 MiniMax MoE layers. DeepSeek-V4-Flash layers 0--2 select by fixed token-identifier lookup and are excluded from learned-row statistics; layers 3--42 use learned rows. MiniMax-M2.7 uses learned selector rows in all 62 layers. Both models have 256 routed experts.

The public checkpoints are \texttt{deepseek-ai/DeepSeek-V4-Flash}, revision \url{60d8d70770c6776ff598c94bb586a859a38244f1}, and \texttt{MiniMaxAI/MiniMax-M2.7}, revision \url{d494266a4affc0d2995ba1fa35c8481cbd84294b}. Table~\ref{tab:publicmain} reports their layer-averaged input and learned-row statistics.

\subsection{Final-Layer Visualization and Clustering Measures}
\label{app:clusterprotocol}
\begin{figure}[H]
\centering
\includegraphics[width=\linewidth]{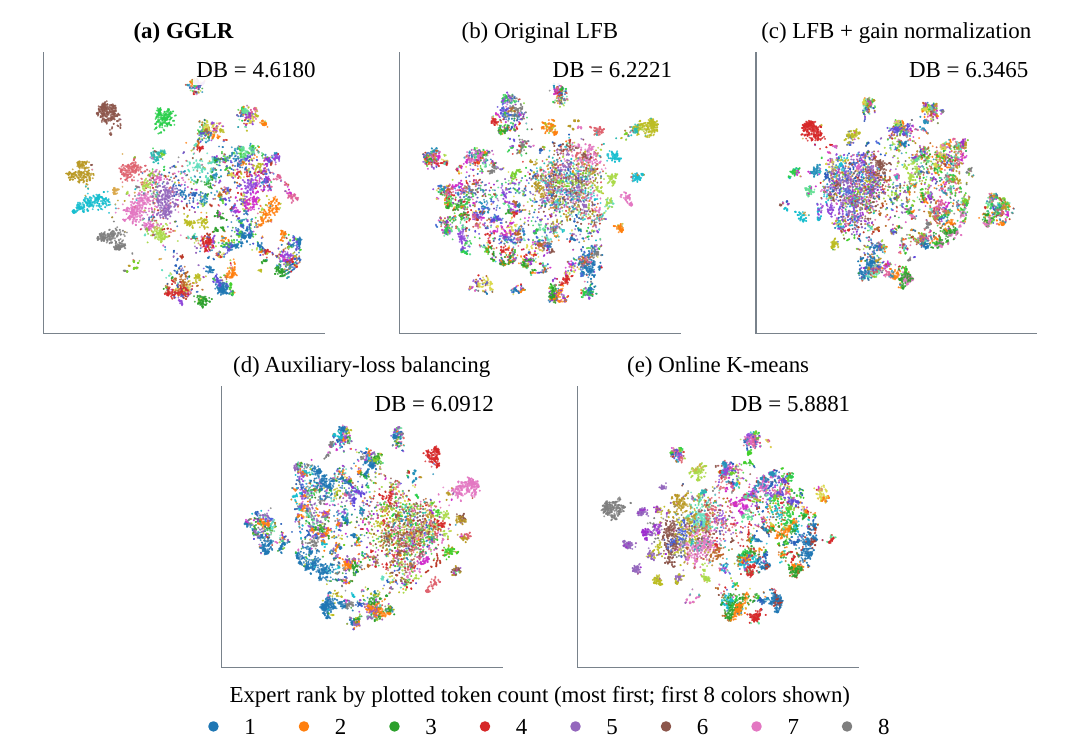}
\caption{\textbf{GGLR and all four controlled baselines.} Final-layer inputs at the same 8,192 token positions use independently fitted t-SNE projections. Colors identify the first recorded selected expert, ranked within each panel by decreasing plotted token count. One fixed palette maps ranks to colors; equal colors do not identify equivalent experts across models. Axes are model-local t-SNE coordinates. DB uses all original vectors before projection; lower is better, and GGLR has the lowest value. Each token has one visualization label; actual routing still uses two experts.}
\label{fig:populationclusters}
\end{figure}

Figure~\ref{fig:populationclusters} uses the saved raw router inputs from the final MoE layer (layer index 15, input dimension 1,024) for all five controlled models. Figure~\ref{fig:publicclusters} uses the final MoE layer of DeepSeek-V4-Flash (layer 42, input dimension 4,096) and MiniMax-M2.7 (layer 61, input dimension 3,072). Each model contributes all 8,192 saved vectors. The five controlled models share held-out token positions; the public captures use a separate Nemotron-CC-v2 sample with each model's native tokenizer. Expert labels are local to each model.

For this clustering analysis, each token is labeled by the first column of its recorded selected-expert array. This defines disjoint groups without duplicating token vectors. It is distinct from the overlapping expert populations used to compute the evaluation population means in Table~\ref{tab:geometry} and Table~\ref{tab:publicmain}, where each token enters multiple experts' groups. The label denotes a recorded selected expert, not uniformly the highest-scoring expert: MiniMax's native Top-8 operation does not sort its selected indices. All 32 labels occur in the controlled samples; 153 and 115 of the 256 expert labels occur in the DeepSeek and MiniMax samples, respectively.

For Figures~\ref{fig:populationclusters} and~\ref{fig:publicclusters}, expert labels are ranked separately within each panel by decreasing plotted token count, with original expert identifier breaking ties. The same fixed categorical palette assigns a color to each rank in every panel; this ranking is used solely for within-panel color coding of the single-label visualization.

Let $G$ be the number of nonempty visualization groups, $\overline{\mathbf h}^{\mathrm{vis}}_i$ the sample mean of group $i$, and $s_i$ the mean Euclidean distance of its vectors to that mean. The Davies--Bouldin (DB) index is
\begin{equation}
\mathrm{DB}=\frac{1}{G}\sum_{i=1}^{G}\max_{j\ne i}\frac{s_i+s_j}{\|\overline{\mathbf h}^{\mathrm{vis}}_i-\overline{\mathbf h}^{\mathrm{vis}}_j\|_2}.
\label{eq:db}
\end{equation}
DB uses the original FP32 vectors with Euclidean distance, without additional centering, normalization, or dimensionality reduction (Equation~\ref{eq:db}). We use scikit-learn's Davies--Bouldin implementation\footnote{\url{https://scikit-learn.org/1.8/modules/clustering.html\#davies-bouldin-index}} on the full 8,192-vector sample; lower values indicate a smaller dispersion-to-separation ratio. This final-layer, single-label statistic is separate from layer-averaged and overlapping-assignment measurements.

The visualization applies randomized principal component analysis (PCA) to 50 components without whitening, followed by t-SNE with Euclidean distance, perplexity 100, PCA initialization, automatic learning rate, and 1,000 iterations. The projection uses a fixed random seed. Projection is fitted independently for each model without expert labels; labels color the resulting points only. All saved points are retained. The displayed panels reuse these fitted coordinates, and the annotated DB values are computed before projection.

\clearpage
\subsection{WikiText-2 Evaluation}
\label{app:wikitext}
We use the complete test split of \path{Salesforce/wikitext} \citep{merity2016pointer}, configuration \path{wikitext-2-raw-v1}.\footnote{\url{https://huggingface.co/datasets/Salesforce/wikitext}} All 4,358 rows, including empty rows, are joined in dataset order with two newline characters and tokenized as one text. We use the same explicit constructor as training, \path{LlamaTokenizerFast.from_pretrained}, on the DeepSeek-V3-0324 files. Under the evaluation environment's Transformers 5.12.1, the resulting tokenizer is \path{LlamaTokenizer} with Metaspace pre-tokenization. Loading the same files through \path{AutoTokenizer} instead produces ByteLevel pre-tokenization and different token identifiers. For WikiText-2, \path{add_special_tokens=True} inserts no beginning-of-sequence token, and the text produces 318,524 tokens. Reported perplexities use this training-aligned tokenization throughout.

The evaluation processes 155 windows with maximum length 4,096 and stride 2,048, masking previously scored targets in overlapping windows. The first window scores 4,095 targets and the last scores 1,084 targets from its 3,132 input tokens, scoring every token after the first exactly once for 318,523 next-token targets in total. We sum the original fused language-model negative log-likelihood over these targets, divide by their total count, and exponentiate once, excluding auxiliary terms and retaining the final short window.

All five runs in Table~\ref{tab:main} restore their complete model state from step-63,579 checkpoints according to each item's own checkpoint dtype. Parameters are not updated and persistent routing buffers remain unchanged throughout evaluation.

The three-seed comparison (Table~\ref{tab:rebuttal-seeds}) and Run-A ablation suite (Table~\ref{tab:rebuttal-ablation}) are scored in a separate evaluation pass using the same 155-window, 318,523-target protocol with \texttt{add\_special\_tokens=False}; specifically, the GGLR Run-A entry in that pass evaluates the same checkpoint as Table~\ref{tab:main}.

\end{document}